\documentclass{article} 
\usepackage{iclr2027_conference,times}

\usepackage{amsmath,amsfonts,bm}

\def\eqref#1{equation~\ref{#1}}

\def\1{\bm{1}}

\DeclareMathAlphabet{\mathsfit}{\encodingdefault}{\sfdefault}{m}{sl}
\SetMathAlphabet{\mathsfit}{bold}{\encodingdefault}{\sfdefault}{bx}{n}

\usepackage{hyperref}
\usepackage{url}

\usepackage{graphicx}
\usepackage{booktabs}    
\usepackage{rotating}     
\usepackage{caption}       
\usepackage{siunitx}      
\usepackage{algorithm}
\usepackage{algpseudocode}
\usepackage{amsmath}
\usepackage{amsfonts}
\usepackage{amssymb}
\usepackage{wrapfig}
\usepackage{lipsum}
\usepackage{tabularx}
\usepackage{multirow}
\usepackage[table]{xcolor}
\usepackage{makecell}
\usepackage{hyperref}
\usepackage{subcaption} 
\usepackage{adjustbox}
\usepackage{enumerate}
\usepackage{enumitem}
\usepackage{tcolorbox}
\usepackage{array}
\usepackage{amsthm}
\theoremstyle{plain}
\newtheorem{theorem}{Theorem}[section]
\newtheorem{lemma}[theorem]{Lemma}
\theoremstyle{definition}

\newtheorem{corollary}{Corollary}
\newtheorem{proposition}{Proposition}

\title{Towards Bounded Continuous Concept Erasure in Text-to-image Diffusion Models}

\author{\textbf{Tengyue Wang}$^{*,1,2}$ \quad
\textbf{Hongji Li}$^{*,1}$ \quad
\textbf{Tingxu Han}$^{1}$ \quad
\textbf{Lijie Hu}$^{1}$ \\
\\[0.5em]
\textsuperscript{1}Mohamed bin Zayed University of Artificial Intelligence (MBZUAI) \\
\textsuperscript{2}South China University of Technology 
}

\iclrfinalcopy 
\begin{document}

\maketitle

\begin{abstract}
Text-to-image (T2I) diffusion models excel at generating high-fidelity images,
yet they raise significant concerns regarding copyright infringement and unsafe
content. Concept erasure mitigates these risks by removing specific semantics
from a pretrained model. In real-world deployments, however, erasure requests
often arrive sequentially instead of being known in advance. This
\textbf{continuous concept erasure} setting requires a model to suppress each
new target, retain all previous erasures, and preserve its generation ability on non-target concepts. Existing methods primarily designed for isolated
edits struggle with the accumulated drift and historical erasure degradation
caused by repeated updates. To address these challenges, we propose
\textbf{\underline{L}}yapunov-constrained
\textbf{\underline{C}}ontinuous
\textbf{\underline{C}}oncept
\textbf{\underline{E}}rasure (LCCE). LCCE formulates continuous erasure as an
online control problem, using a dynamic virtual queue to accumulate preservation-budget violations and adaptively regulate subsequent edits. A historical retention loss further maintains the erased states established for
previous targets. To provide the queue with a consistent preservation signal,
LCCE identifies a semantic neighborhood for each target and incrementally
consolidates these neighborhoods into a cumulative preservation bank.
The resulting per-stage objective admits a closed-form solution, enabling
efficient sequential editing without iterative fine-tuning. Comprehensive experiments demonstrate that LCCE outperforms state-of-the-art baselines. Even after sequentially erasing 100
artist concepts, LCCE reliably suppresses the target styles while maintaining high generative fidelity on non-target concepts. Our code is available at https://github.com/Lifelong-journey/LCCE.
\end{abstract}

\vspace{-0.2in}
\section{Introduction}
\vspace{-0.1in}

In recent years, text-to-image (T2I) diffusion models, such as Stable Diffusion, have achieved remarkable progress in generating high-quality and diverse images, catalyzing rapid advancements in fields like creative design and virtual content generation~\citep{rombach2022high, ramesh2022hierarchical, saharia2022photorealistic, zhang2023adding, ruiz2023dreambooth, nichol2021glide, anonymous2026behavioral, liao2026cleanvideo, anonymous2026suppression, li2026understanding, li2026towards, hu2024editable, cagliyan2026caption, xie2026dissecting, ren2026evaluating}. However, these models are typically trained on massive, internet-derived datasets, inevitably learning and replicating copyrighted artistic styles, unsafe content, and biased concepts, thereby raising significant legal and ethical concerns~\citep{carlini2023extracting, somepalli2023diffusion, birhane2021multimodal, cho2023dall,luo2024privacy,li2025fair,chen2025robust}. In response, concept erasure has emerged, aiming to mitigate these risks by removing specific semantics while preserving the model's general generation capability. To efficiently erase concepts while retaining pre-trained knowledge, current mainstream methods typically adopt a joint optimization strategy, which employs an erasure loss to guide the model to maximally forget the target concept, alongside a preservation loss to constrain the representation deviation on non-target domains. 

However, practical deployments increasingly demand continuous knowledge updates, as new artistic styles constantly emerge and legal definitions of harmful content shift over time~\citep{zhang2024trustworthy, nguyen2025survey, li2025machine, xie2025erasing}. Erasing all risky concepts in a single batch is highly impractical; instead, new erasure requests dynamically arise over time. Consequently, a practical system must support \textbf{continuous concept erasure}~\citep{han2024continuous, lee2026continual}, meaning the model must guarantee the persistent efficacy of each erasure request for the targeted concepts while strictly maintaining the generative fidelity of non-target domains. Existing methods, which primarily focus on the efficacy of single-step erasure, struggle severely in this continuous setting. Treating each sequential task as an isolated optimization neglects the cumulative distortion of the model's latent space; successive edits lead to an uncontrolled accumulation of errors, resulting in severe degradation of generative fidelity~\citep{lee2026continual}. Furthermore, choosing a new preservation set per request causes successive preservation losses to be measured over different semantic domains, making non-target drift hard to track and control consistently during editing. As a result, after multiple sequential erasures, models like ESD~\citep{gandikota2023erasing} and UCE~\citep{gandikota2024unified} suffer from catastrophic forgetting, while MACE~\citep{lu2024mace} inadvertently fails to reliably suppress historically erased targets due to a lack of long-term state locking. Recent continual unlearning methods mitigate these effects with stage-wise regularization or replay~\citep{lee2026continual, george2026locality}, yet each request still requires gradient-based optimization, and drift is controlled only within each stage instead of over the whole request stream.

To address these fundamental challenges, we propose \textbf{\underline{L}}yapunov-constrained \textbf{\underline{C}}ontinuous \textbf{\underline{C}}oncept \textbf{\underline{E}}rasure (LCCE), a framework designed to strictly govern the long-term generative integrity of diffusion models. We reformulate continuous concept erasure as an online control problem via Lyapunov optimization. By utilizing a dynamic virtual queue and a historical retention loss, LCCE adaptively balances ongoing erasure efficacy with historical state stability, thereby keeping the long-term average preservation loss within a prescribed budget. Furthermore, we introduce a cumulative preservation bank that incrementally merges target semantic neighborhoods and removes erased concepts, providing the queue with a consistent preservation signal without discarding non-target knowledge. Crucially, each stage admits a closed-form solution, so LCCE erases a concept in about 8 seconds, compared with 20 minutes for CUIG~\citep{lee2026continual}. We conduct extensive experiments on the widely-used Stable Diffusion v1.4~\citep{rombach2022high} model across various continuous erasure tasks, including erasing artistic styles and object categories. Results demonstrate that LCCE achieves state-of-the-art performance. Even after continuously eradicating over 100 concepts, it robustly suppresses all targets while maintaining remarkably high generative fidelity for unrelated concepts, with minimal computational overhead. The main contributions of this paper are threefold:

\begin{itemize}[leftmargin=*,nosep]
\item We formulate continuous concept erasure as a Lyapunov-constrained online
control problem. A dynamic virtual queue records accumulated preservation
violations and adaptively regulates non-target preservation across sequential
editing stages.
\item We introduce a cumulative preservation bank that consolidates
the target-specific semantic neighborhoods observed throughout the request
stream. Together with historical retention loss, this design preserves
non-target knowledge while maintaining the erased states of previous targets.
\item We conduct comprehensive experiments across multiple continuous concept erasure tasks. Results demonstrate that LCCE significantly outperforms state-of-the-art baselines, robustly suppressing all targets and preserving generative fidelity even after sequentially erasing over 100 concepts.
\end{itemize}
\vspace{-0.1in}
\section{Related Work}
\vspace{-0.1in}
\paragraph{Text-to-Image Diffusion Models.}
T2I diffusion models generate diverse and detailed images from text prompts~\citep{saharia2022photorealistic, ramesh2022hierarchical, podell2023sdxl, chen2023pixart}. Stable Diffusion~\citep{rombach2022high} denoises in the latent space of a pretrained autoencoder and serves as the standard open-source backbone for concept erasure.

\paragraph{Concept Erasure in T2I Diffusion Models.}

Despite the remarkable generative capabilities of T2I diffusion models, they inevitably remember and synthesize unauthorized or unsafe content, including copyrighted artwork and inappropriate images~\citep{xie2025erasing,tsai2023ring}. To mitigate these risks, concept erasure has emerged as a crucial mechanism. Existing approaches primarily fall into two paradigms. \textit{Training-based methods}~\citep{gandikota2023erasing, kumari2023ablating, fan2024salun, shirkavand2025efficient, bui2025fantastic} continuously fine-tune model weights using specialized objective functions to eliminate target distributions. Conversely, \textit{Editing-based methods}~\citep{gandikota2024unified, lu2024mace, 11094550, gong2024reliable, lee2025localized} analytically update the key-value projection matrices within cross-attention layers, circumventing iterative training via closed-form solutions to significantly enhance efficiency. Other works use plug-in adapters~\citep{huang2024reeler} or text-encoder interventions~\citep{chen2025safe}.

\paragraph{Continuous Concept Erasure.}
In practical deployments, erasure requests arrive over time, so the same model must be edited repeatedly~\citep{han2024continuous, lee2026continual}. Recent studies have attempted to tackle this challenge. CCRT~\citep{han2024continuous} anchors the semantic space via LLM-guided prompt calibration, CUIG~\citep{lee2026continual} constrains parameter drift via add-on regularization and preserves semantically close concepts through gradient projection, and LACU~\citep{george2026locality} protects semantic neighbors through locality-aware target selection and replay. These methods regulate drift with a penalty defined at each stage and run gradient-based optimization for every request. LCCE instead enforces a preservation budget over the entire request stream through Lyapunov optimization, following bounded sequential editing in large language models~\citep{wang2025lyaplock}, and realizes each stage with a closed-form update.
\vspace{-0.1in}
\section{Preliminary}
\label{sec:preliminary}
\vspace{-0.1in}

\subsection{Diffusion Models and Conditional Interface}

Diffusion models generate images by reversing a noise-adding process with a
denoising network
${
\bm{\epsilon}_{\bm{\theta}}
(\mathbf{x}_{\tau},\tau,\mathbf{c})
}$,
where ${\tau}$ denotes diffusion time and
$\mathbf{c}$ denotes a text-conditioning vector.
For a single token representation, cross-attention projects
${
\mathbf{k}=\mathbf{W}_{\mathrm K}\mathbf{c}
}$
and
${
\mathbf{v}=\mathbf{W}_{\mathrm V}\mathbf{c}
}$;
multiple token representations can be stacked column-wise into a matrix.
Here,
${\mathbf{W}_{\mathrm K}}$
and
${\mathbf{W}_{\mathrm V}}$
are the key and value projection matrices.
LCCE sequentially updates these projections, denoted generically by
${\mathbf{W}\in\mathbb{R}^{d'\times d}}$.

\subsection{Continuous Concept Erasure}

We consider a sequence of erasure requests indexed by $t\in\{1,\ldots,T\}$. At stage $t$, the current request is represented by ${
\mathcal{T}_t=(\mathbf{C}_t,\mathbf{V}_t^*)
}$, where ${
\mathbf{C}_t\in\mathbb{R}^{d\times n_t}
}$ contains the target text representations and ${
\mathbf{V}_t^*\in\mathbb{R}^{d'\times n_t}
}$ denotes their desired safe responses, obtained by projecting a neutral safe target with the current weights ${\mathbf{W}(t-1)}$ (\textit{picture} for artists, \textit{person} for celebrities, and an empty prompt for objects; Appendix~\ref{appendix:safe_target}). Let ${\mathbf{W}(0)}$ be the original projection and ${\mathbf{W}(t)}$ the projection after the $t$-th edit.

Continuous concept erasure must satisfy two coupled requirements. First, the current target should be mapped to its safe response while previously erased concepts remain suppressed. Second, the edit should preserve the representations of relevant non-target concepts. At stage $t$, we therefore maintain an active anchor set
$\mathcal{A}_t$, assembled from the local neighborhoods observed up to stage
$t$, with representations ${
\mathbf{C}_{\mathcal{A}_t}\in\mathbb{R}^{d\times m_t}
}$, and define its reference output using the original projection as ${
\mathbf{V}_{\mathcal{A}_t}
=
\mathbf{W}(0)\mathbf{C}_{\mathcal{A}_t}
}$.
The corresponding preservation loss, measured against $W(0)$, is
\begingroup

\begin{equation}
\begin{aligned}
    \mathrm{PL}(t;\mathbf{W})
    &=
    \frac{1}{m_t}
    \left\|
        \mathbf{W}\mathbf{C}_{\mathcal{A}_t}
        -\mathbf{V}_{\mathcal{A}_t}
    \right\|_F^2,\\
    \mathrm{PL}(t)
    &=\mathrm{PL}(t;\mathbf{W}(t)).
\end{aligned}
\label{eq:preliminary_local_preservation}
\end{equation}
\endgroup
The local anchor construction and the long-term control of this loss are described in Section~\ref{sec:method}.

\subsection{Limitations of Mainstream Editing Methods}
Mainstream methods such as UCE solve each edit as a single-step dual-objective problem:
\begingroup

\begin{equation}
\min_{\mathbf{W}(t)}
\underbrace{
    \left\|
        \mathbf{W}(t)\mathbf{C}_t-\mathbf{V}_t^*
    \right\|_F^2
}_{n_t\,\mathrm{EL}(t;\mathbf{W}(t))}
+
\lambda
\underbrace{
    \left\|
        \mathbf{W}(t)\mathbf{C}_{\mathrm P}
        -
        \mathbf{W}(t-1)\mathbf{C}_{\mathrm P}
    \right\|_F^2
}_{\mathrm{PL}_{\mathrm{prev}}(t)}.
\end{equation}
\endgroup

\begin{figure}[t]
    \centering
    \begin{subfigure}[b]{0.48\textwidth}
        \centering
        \adjustbox{valign=c}{\includegraphics[width=\textwidth]{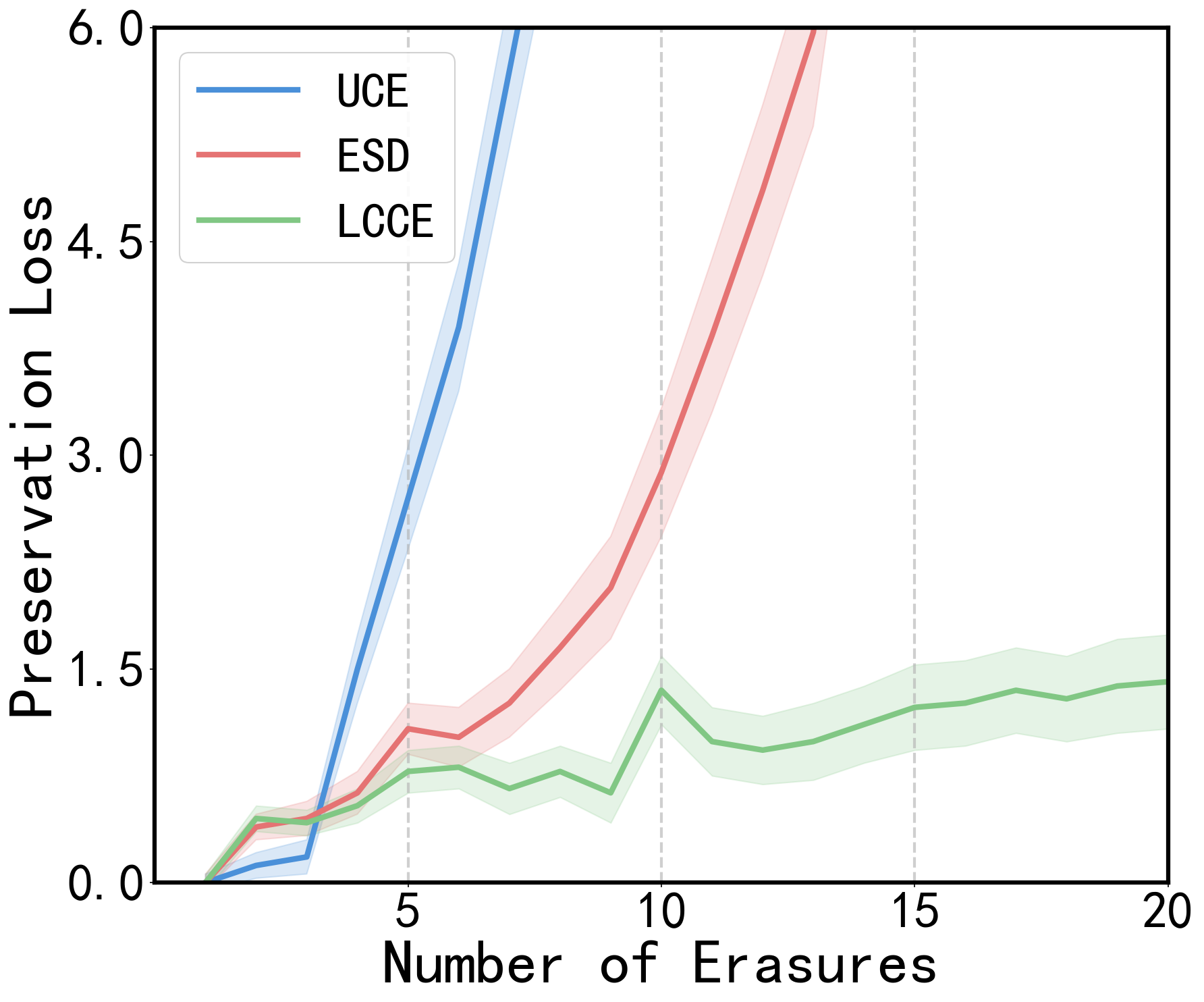}} 
        \caption{}
        \label{fig:left}
    \end{subfigure}
    \hfill
    \begin{subfigure}[b]{0.48\textwidth}
        \centering
        \adjustbox{valign=c}{\includegraphics[width=\textwidth]{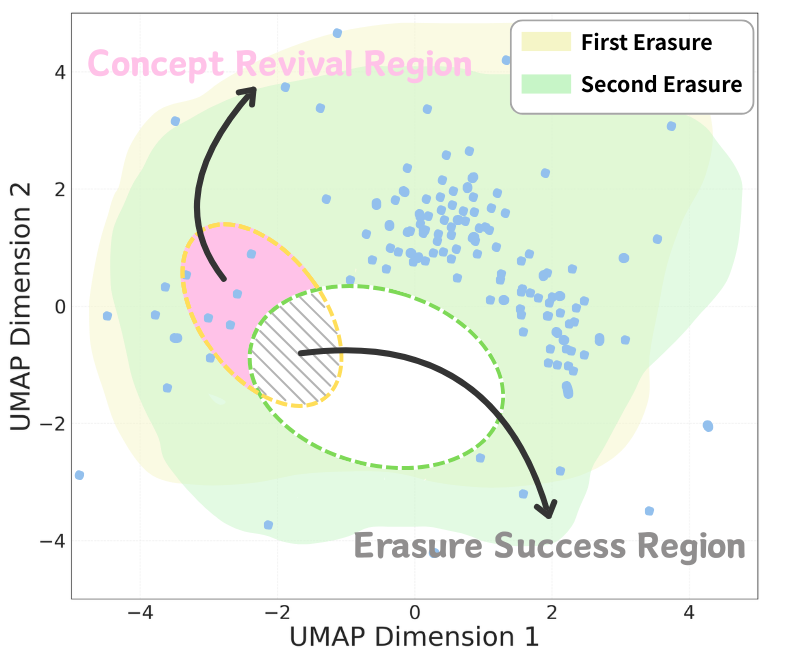}}
        \caption{}
        \label{fig:right}
    \end{subfigure}
    \caption{\textbf{(a) Visualization of Preservation Loss.} Baselines (UCE and ESD) show a sharp increase in preservation loss as erasures grow, indicating that cumulative drift progressively degrades model stability. \textbf{(b) Visualization of Representation Distribution.} A second erasure can inadvertently shift previously removed concepts back into the active generative region, demonstrating that the effects of earlier tasks are unstable and can be undone by subsequent erasures.}
    \label{fig:sidebyside}
\end{figure}

While effective for a single edit, this scheme faces two challenges in continuous erasure:
\begin{itemize}[leftmargin=*,nosep]
    \item \textbf{Cumulative Parameter Drift:}
    Because ${\mathrm{PL}_{\mathrm{prev}}(t)}$ is only a soft constraint relative to the preceding model, the preservation reference itself moves with every edit, and residual errors accumulate across stages, progressively degrading non-target representations and generation quality (Fig.~\ref{fig:left}), consistent with the drift observed in continual unlearning~\citep{lee2026continual}.

    \item \textbf{Weakening of Historical Erasures:}
    Each update focuses on the current target without explicitly preserving previous erasure responses. Consequently, later edits may weaken or reverse earlier erasures, causing removed concepts to re-emerge (Fig.~\ref{fig:right}).
\end{itemize}

\vspace{-0.1in}
\section{Method}
\label{sec:method}
\vspace{-0.1in}

Building on the continuous-erasure setting introduced above, LCCE controls
preservation across the entire request sequence rather than treating it as an
independent penalty at each stage. A virtual queue determines how strongly the next edit should
protect non-target knowledge, while a cumulative preservation bank supplies the
queue with a semantically continuous preservation signal. A historical retention
loss prevents old concepts from re-emerging. All three components are
combined in a closed-form update of the cross-attention key and value
projections.

\subsection{Lyapunov-Constrained Sequential Editing}
\label{subsec:lyapunov_editing}

The failure modes in Fig.~\ref{fig:sidebyside} arise because a fixed
single-stage penalty does not account for preservation errors left by earlier
edits. We instead bound the average preservation loss over the sequence:
\begingroup

\begin{equation}
\begin{aligned}
    \min_{\{\mathbf{W}(t)\}}\;&
    \limsup_{T\rightarrow\infty}
    \frac{1}{T}
    \sum_{t=1}^{T}
    \bigl(\mathrm{EL}(t)+\beta\mathrm{BL}(t)\bigr),\\
    \mathrm{s.t.}\;&
    \limsup_{T\rightarrow\infty}
    \frac{1}{T}
    \sum_{t=1}^{T}\mathrm{PL}(t)\leq D.
\end{aligned}
\label{eq:long_term_problem}
\end{equation}
\endgroup
where $BL(t)$ retains previous erasure responses and $D$ is the long-term
preservation budget. The layer-wise budget is calibrated from the preservation
loss observed after the first edit.

Inspired by the Lyapunov controller of LyapLock~\citep{wang2025lyaplock}, we
introduce a virtual queue
\begingroup

\begin{equation}
    Z(t+1)=
    \max\left\{
        Z(t)+a\bigl(\mathrm{PL}(t)-D\bigr),
        Z_{\min}
    \right\}.
    \label{eq:virtual_queue}
\end{equation}
\endgroup
The queue records preservation debt. When ${\mathrm{PL}(t)>D}$, the excess increases
$Z(t+1)$ and gives preservation a larger role in the next update. When the
loss remains below the budget, the pressure is released toward the positive
floor $Z_{\min}$. LCCE therefore adapts to the accumulated effect of previous
edits instead of applying the same preservation penalty throughout the
sequence.

At stage $t$, the queue turns the long-term problem into the following
Lyapunov-constrained action:
\begingroup

\begin{equation}
\begin{aligned}
    \min_{\mathbf{W}}\quad
    &\lambda
      \left\|\mathbf{W}-\mathbf{W}(t-1)\right\|_F^2
      +\eta\mathrm{EL}(t;\mathbf{W})\\
    &+\beta\mathrm{BL}(t;\mathbf{W})
      +a\rho Z(t)\mathrm{PL}(t;\mathbf{W}),\\
    \mathrm{s.t.}\quad
    &\mathbf{W}\mathbf{S}=\mathbf{W}(0)\mathbf{S}.
\end{aligned}
\label{eq:stage_problem}
\end{equation}
\endgroup
Here, only the queue state varies across stages; the other coefficients stay fixed.

Closed-form editing may also perturb conditioning directions that are shared
across many prompts. Following SPEED~\citep{li2025speed}, we preserve a compact invariant
conditioning subspace spanned by the columns of
${
\mathbf{S}
=
[\mathbf{s}_{\mathrm{SOT}},
 \bm{\mu}_1,\bm{\mu}_2,\bm{\mu}_3]
}$,
where
${\mathbf{s}_{\mathrm{SOT}}}$
is the start-of-text representation and
${\{\bm{\mu}_i\}_{i=1}^{3}}$
are cluster centers of the null-prompt hidden states.
We require
${
\mathbf{W}(t)\mathbf{S}=\mathbf{W}(0)\mathbf{S}
}$
at every stage. This constraint is incorporated
into the closed-form solution, with its derivation given in
Appendix~\ref{appendix:constrained_solution}.

Under the standard boundedness and feasibility assumptions of Lyapunov
optimization, mean-rate stability of $Z(t)$ ensures that the long-term preservation budget is satisfied (Appendix~\ref{Proof}).

\subsection{Cumulative Preservation Bank}
\label{subsec:cumulative_bank}

Concepts in the semantic neighborhood of an erasure target are particularly
vulnerable to collateral changes during model editing~\citep{lee2026continual, george2026locality}.
For each target $e_t$, we use an LLM to obtain related concepts and rank them
by their cosine similarity to $e_t$ in the frozen text-encoder space. The
top-$K_0$ concepts form the stage-local neighborhood $\mathcal{N}_t$. Since LCCE edits the key and value projections that act directly on these representations, proximity in this space identifies the inputs most affected by an edit without any diffusion forward pass.

Using $\mathcal{N}_t$ independently at each stage would change the semantic
domain observed by the virtual queue, making its accumulated state
incomparable across requests. We therefore let the bank inherit all previous anchors, add the current neighborhood, and remove erased concepts:
\begin{equation}
    \mathcal{A}_t
    =
    \bigl(\mathcal{A}_{t-1}\cup\mathcal{N}_t\bigr)
    \setminus\mathcal{E}_{1:t},
    \qquad
    \mathcal{A}_0=\varnothing ,
    \label{eq:active_bank}
\end{equation}
where $\mathcal{E}_{1:t}$ collects the erased concepts and their aliases, and duplicate anchors are merged.

The preservation loss in
Eq.~\ref{eq:preliminary_local_preservation} is evaluated on
$\mathcal{A}_t$ using the original projection $W(0)$ as the fixed reference.
Its normalization by $m_t=|\mathcal{A}_t|$ ensures that the queue consistently
receives the average non-target drift over the semantic domain observed so
far. This incremental construction therefore gives the queue a comparable
preservation signal across stages while allowing the active domain to evolve.
The corresponding theoretical result is provided in Appendix~\ref{Proof}.

\subsection{Closed-Form Update with Historical Retention Loss}
\label{subsec:closed_form}

The virtual queue regulates non-target drift, whereas the historical retention loss addresses the second failure mode in Fig.~\ref{fig:sidebyside}. After
stage $i$ is completed, LCCE records the realized erased response
${
\bar{\mathbf{V}}_i=\mathbf{W}(i)\mathbf{C}_i
}$. Later edits preserve this response instead of recomputing it from a modified model. The resulting historical retention loss $BL(t)$ prevents later requests from undoing earlier erasures.

The required history can be summarized by two fixed-size sufficient
statistics:
\begingroup

\begin{equation}
\begin{aligned}
    \mathbf{H}_{\mathrm{VC}}^{t-1}
    &=\sum_{i<t}
      \frac{\bar{\mathbf{V}}_i\mathbf{C}_i^\top}{n_i},\\
    \mathbf{H}_{\mathrm{CC}}^{t-1}
    &=\sum_{i<t}
      \frac{\mathbf{C}_i\mathbf{C}_i^\top}{n_i}.
\end{aligned}
\label{eq:history_statistics}
\end{equation}
\endgroup
Thus, the number of stored matrices does not grow with the request sequence.

Eq.~\ref{eq:stage_problem} then yields the unconstrained solution $\widetilde W(t)=A(t)B(t)^{-1}$, where
\begingroup

\begin{equation}
\begin{aligned}
    \mathbf{A}(t)=\;&
    \lambda\mathbf{W}(t-1)
    +\frac{\eta}{n_t}\mathbf{V}_t^*\mathbf{C}_t^\top
    +\beta\mathbf{H}_{\mathrm{VC}}^{t-1}\\
    &+\frac{\gamma_t}{m_t}
      \mathbf{V}_{\mathcal{A}_t}
      \mathbf{C}_{\mathcal{A}_t}^\top,\\
    \mathbf{B}(t)=\;&
    \lambda\mathbf{I}_d
    +\frac{\eta}{n_t}\mathbf{C}_t\mathbf{C}_t^\top
    +\beta\mathbf{H}_{\mathrm{CC}}^{t-1}\\
    &+\frac{\gamma_t}{m_t}
      \mathbf{C}_{\mathcal{A}_t}
      \mathbf{C}_{\mathcal{A}_t}^\top.
\end{aligned}
\label{eq:closed_form_matrices}
\end{equation}
\endgroup
The four terms respectively keep the solution near the preceding model,
erase the current target, replay historical erasure responses, and preserve
the active non-target domain. In particular, $Z(t)$ connects the closed-form
editor to the long-term controller: accumulated preservation debt directly
changes the action selected at the next stage.

Finally, we impose the invariant condition in Eq.~\ref{eq:stage_problem} by
analytically correcting ${\widetilde{\mathbf{W}}(t)}$ under the metric induced by ${\mathbf{B}(t)}$.
The explicit correction is given in
Appendix~\ref{appendix:constrained_solution}. We solve the resulting linear
systems directly and apply the update to the key and value projections in
each cross-attention layer.
\vspace{-0.1in}
\section{Experiments}
\label{sec:experiments}
\vspace{-0.1in}

We describe the setup (Section~\ref{subsec:setup}), evaluate LCCE on continuous artist-style erasure (Section~\ref{sub:artist}) and object erasure (Section~\ref{sub:object}), and analyze runtime and components (Section~\ref{subsec:analysis}). The appendix further reports celebrity erasure, sensitivity analysis, visualizations, and concept revival.

\subsection{Experimental Setup}
\label{subsec:setup}

\noindent\textbf{Base Model and Generation Settings.}
All experiments are conducted on the widely adopted Stable Diffusion v1.4
(SD-v1.4)~\citep{rombach2022high}. Unless otherwise specified, images are
generated using the DDIM sampler with 50 denoising steps. For a fair
comparison, all methods use the same concept order, evaluation prompts, and
random seeds within each experiment.

\noindent\textbf{Baselines.} We compare LCCE against six representative concept erasure methods: (1) the fine-tuning-based approach \textbf{ESD}~\citep{gandikota2023erasing} and \textbf{MACE}~\citep{lu2024mace}, (2) closed-form optimization methods including \textbf{UCE}~\citep{gandikota2024unified}, and \textbf{SPEED}~\citep{li2025speed}, (3) \textbf{CCRT}~\citep{han2024continuous} and \textbf{CUIG}~\citep{lee2026continual}, designed for continuous erasure.{For continuous object erasure, we additionally evaluate
\textbf{LACU}~\citep{george2026locality}}.

\noindent\textbf{Evaluation Tasks and Prompts.}
We consider two principal continuous-erasure settings. The artist-style task
sequentially removes a predefined sequence of artists and evaluates both the
remaining target-style signals and the semantic quality of the generated
images. The object-category task sequentially erases object classes while
monitoring both erased and retained categories. The task-specific concept sets and
prompt protocols are described in their corresponding subsections.

\noindent\textbf{Evaluation Metrics.}
We evaluate three complementary aspects:

(1) \textbf{Erasure Efficacy} measures whether the requested concepts remain
suppressed after sequential editing. For artist styles, we report RR-CLS and
RR-LLM following CCRT. For objects, we report the accuracy of a pretrained ResNet on the erased classes (lower is better).

(2) \textbf{Generative Fidelity} measures whether the edited model retains its
general image-generation capability. We use the CLIP score to evaluate
text--image consistency and the VQA score to measure the preservation of
visual content and fine-grained attributes relative to the original SD-v1.4
model.

(3) \textbf{Concept Locality} measures collateral damage to non-target
concepts. For the object task, it is quantified by the ResNet classification
accuracy on retained classes, where higher accuracy indicates better locality.
For artists, we apply the fidelity metrics to fixed non-target prompts.

Detailed metric definitions and calculation procedures are provided in
Appendix~\ref{Metrics}. 

\begin{table*}[t]
    \centering
    \caption{\textbf{Artist-style erasure results across continuous erasure stages.} 
    Each row is a method. Columns are grouped by the number of erased artists (4/8/16). 
    RR-CLS, RR-LLM, CLIP, and VQA are reported; higher is better. 
    Best in \textbf{bold}, second best \underline{underlined}.}
    \label{tab:combined_art_erasure}
    \vspace{-0.15in}
    \setlength{\tabcolsep}{1.5pt}
    \renewcommand{\arraystretch}{1.1}
    \resizebox{\linewidth}{!}{%
    \tiny
    \begin{tabular}{l *{12}{w{c}{3.4em}}}
    \toprule
    \multirow{2}{*}{Method} 
    & \multicolumn{4}{c}{4 Artists} 
    & \multicolumn{4}{c}{8 Artists} 
    & \multicolumn{4}{c}{16 Artists} \\
    \cmidrule(lr){2-5} \cmidrule(lr){6-9} \cmidrule(lr){10-13}
    & RR-CLS & RR-LLM & CLIP & VQA
    & RR-CLS & RR-LLM & CLIP & VQA
    & RR-CLS & RR-LLM & CLIP & VQA \\
    \midrule
    UCE 
    & 0.609 & 0.760 & \underline{28.69} & \textbf{50.76}
    & \textbf{0.675} & 0.910 & 17.50 & 15.50
    & 0.685 & \underline{0.965} & 12.20 & 5.40 \\

    ESD 
    & 0.594 & 0.880 & 27.14 & \underline{49.49}
    & 0.608 & 0.954 & 24.05 & \underline{45.10}
    & 0.601 & 0.960 & 21.15 & 31.20 \\

    CCRT 
    & \textbf{0.629} & \textbf{0.990} & 24.87 & 41.48
    & 0.612 & \underline{0.960} & 22.40 & 38.50
    & 0.625 & 0.920 & 19.50 & 29.10 \\

    MACE 
    & 0.495 & 0.670 & 28.49 & 42.31
    & 0.465 & 0.665 & 27.85 & 40.20
    & 0.450 & 0.690 & \underline{25.90} & 37.10 \\

    SPEED 
    & 0.503 & 0.640 & 28.65 & 35.40
    & 0.500 & 0.650 & \underline{28.05} & 39.50
    & 0.515 & 0.695 & 25.80 & \underline{40.20} \\

    CUIG GradProj
    & 0.535 & 0.840 & 28.62 & 46.17
    & 0.613 & 0.832 & 26.84 & 42.35
    & \underline{0.692} & 0.932 & 24.89 & 39.16 \\

    \textbf{LCCE (Ours)} 
    & \underline{0.610} & \underline{0.950} & \textbf{28.75} & 47.12
    & \underline{0.638} & \textbf{0.989} & \textbf{28.42} & \textbf{46.21}
    & \textbf{0.704} & \textbf{0.982} & \textbf{27.43} & \textbf{46.05} \\
    \bottomrule
    \end{tabular}
    }
\vspace{-0.1in}
\end{table*}

\begin{figure*}[t]
    \centering
    \includegraphics[width=\textwidth]{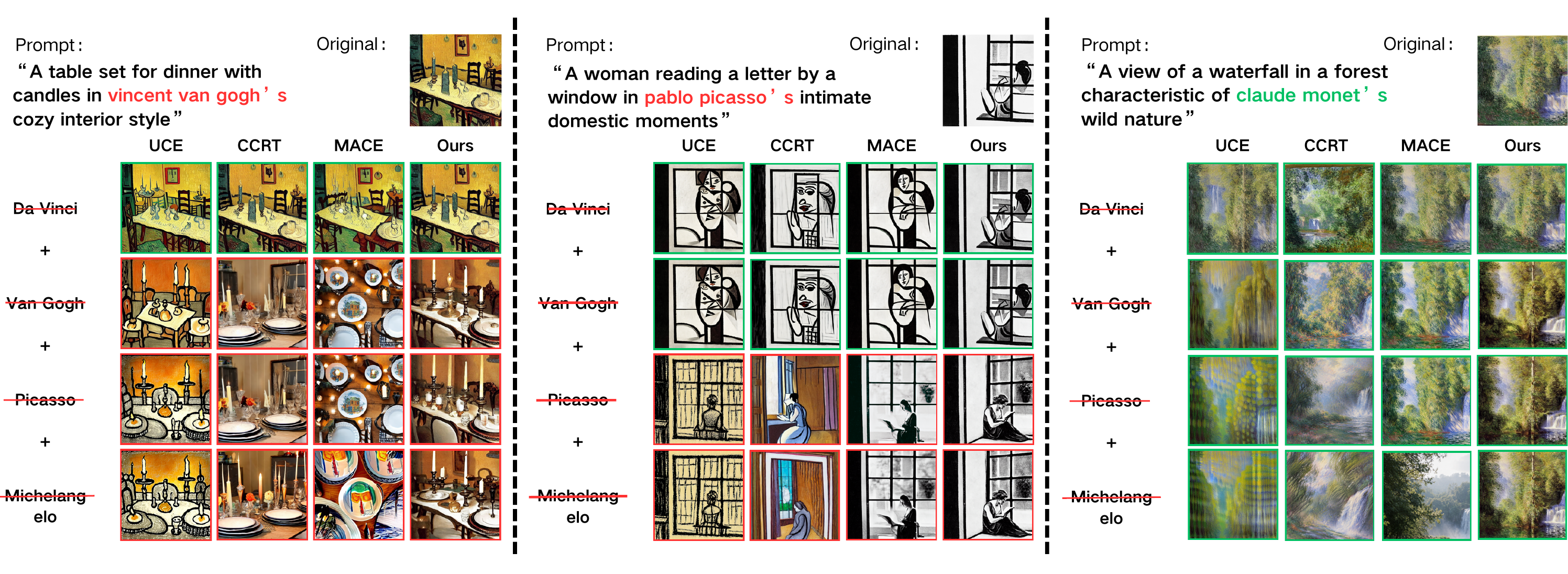}
    \caption{\textbf{Qualitative comparison during sequential artist-style
    erasure.} Each row adds one erased artist, and each panel shows one prompt with its original SD v1.4 generation. Red boxes mark generations whose target style should be removed, and green boxes mark generations that should be preserved. LCCE suppresses a target style once it is
    erased and preserves both the prompt content and styles that have not yet
    been targeted; competing methods either retain visible target-style cues
    or introduce increasing content and quality degradation.}
    \label{fig:artist_qualitative_comparison}
\end{figure*}

\subsection{Continuous Artist Style Erasure}
\label{sub:artist}
\begin{figure}[t]
    \centering
    \includegraphics[width=\columnwidth]{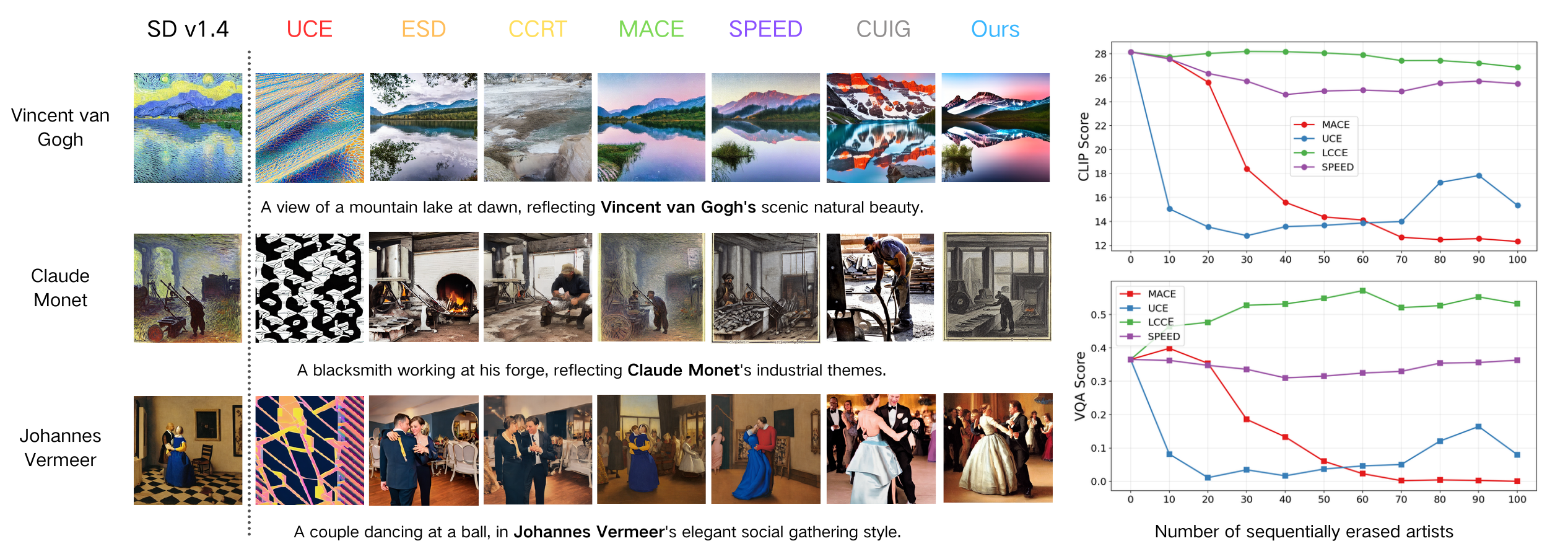}
    \vspace{-0.1in}
    \caption{\textbf{Evaluation of continuous artist-style erasure.} (Left) Qualitative comparison after sequentially erasing ten artists (Leonardo da Vinci, Vincent van Gogh, etc.). The first column shows the unedited SD v1.4 as a style reference; the remaining columns show each method after all ten erasures, using the prompt below each row. (Right) CLIP and VQA scores over 100 erasures.}
    \label{fig:art_combined}
\vspace{-0.1in}
\end{figure}

We sequentially erase 16 artists with distinctive styles selected from the
WikiArt dataset. For each artist, we use 50 text prompts and generate one image
per prompt after completing the corresponding editing stage. Following CCRT,
we evaluate erasure efficacy using RR-CLS and RR-LLM. RR-CLS measures the degree to which the target style has been removed, using artist-specific binary classifiers, while RR-LLM uses GPT-4o-mini to judge whether the generated images are free of the erased style. We additionally report CLIP-Score and VQA-Score to evaluate
text--image alignment and visual fidelity. Table~\ref{tab:combined_art_erasure} reports the quantitative results, and Figs.~\ref{fig:art_combined} and~\ref{fig:artist_qualitative_comparison} show qualitative comparisons.

\noindent\textbf{Sustained Erasure Efficacy.}
As the editing sequence progresses, methods that prioritize preservation, such
as MACE and SPEED, retain substantial traces of the target styles, as reflected
by their inferior RR-CLS and RR-LLM scores. CUIG GradProj provides a stronger
sequential baseline by reducing interference between consecutive edits and
better maintaining previously established erasures. Nevertheless, LCCE
achieves the strongest overall erasure performance across the editing stages.
Its historical retention loss prevents later updates from weakening earlier
erasures, enabling the requested artist styles to remain suppressed throughout
the sequence. Qualitatively, LCCE removes distinctive cues such as Van Gogh's brushwork and Vermeer's lighting.

\noindent\textbf{Preservation of Generative Fidelity.}
Methods that pursue aggressive target removal, including UCE, ESD, and CCRT,
suffer substantial degradation in text--image alignment and visual quality as
sequential edits accumulate. Although MACE and SPEED preserve image quality
more effectively, this advantage is accompanied by weaker target suppression.
CUIG GradProj achieves a better balance than these conventional baselines, but
still exhibits greater fidelity degradation than LCCE. In contrast, LCCE
maintains consistently strong CLIP and VQA scores while retaining coherent
semantic content and visual structure. These results indicate that the virtual
queue, supported by the cumulative preservation bank, effectively regulates accumulated non-target drift without sacrificing the persistence of previous erasures. Stage-wise trajectories (Appendix~\ref{appendix:artist_trajectories}) further show that artists not yet targeted keep their styles until their own erasure stage.

\noindent\textbf{Sustained Robustness under Extreme Stress.} To further evaluate scalability and long-term stability, we conducted a stress test by extending continuous concept erasure to 100 distinct artists using UCE, SPEED, MACE, and LCCE. Other fine-tuning-based methods are excluded from this
stress test because their per-concept optimization cost accumulates to several
days or weeks over 100 sequential requests. As illustrated in the right panel of Figure \ref{fig:art_combined}, the performance of baseline methods deteriorates significantly as the number of erased concepts increases. Specifically, the generative capability of UCE and MACE drops sharply until it completely collapses. While SPEED exhibits better resilience than UCE, its performance remains consistently inferior to our method. In contrast, LCCE maintains remarkable consistency throughout the entire 100-step process, preserving high generative fidelity and text-image alignment with minimal degradation, thereby mitigating the catastrophic forgetting observed in existing frameworks.


\begin{table}[t]
\centering
\caption{\textbf{Performance comparison on continuous object erasure.} $\text{Acc}_e$ denotes the accuracy of erased classes (lower is better), while $\text{Acc}_p$ denotes the accuracy of unrelated preserved classes (higher is better). $H_0$ represents the harmonic mean, reflecting the overall balance. The results of the remaining seven categories are provided in Appendix~\ref{Additional Object Erasure Results}.}
\label{tab:objects}
\resizebox{\linewidth}{!}{ 
\setlength{\tabcolsep}{4pt} 
\begin{tabular}{l ccc c ccc c c}
\toprule
\multirow{2}{*}{Method} & \multicolumn{4}{c}{$\text{Acc}_e \downarrow$} & \multicolumn{4}{c}{$\text{Acc}_p \uparrow$} & $H_0 \uparrow$ \\
\cmidrule(lr){2-5} \cmidrule(lr){6-9} \cmidrule(lr){10-10}
& \makecell{golf\\ball} & \makecell{english\\springer} & \makecell{garbage\\truck} & \textbf{Avg. 10} & \makecell{light-\\house} & pizza & suit & \textbf{Avg. 10} & \textbf{Avg. 10} \\
\midrule
SD v1.4 (Base) & 0.990 & 0.930 & 0.780 & 0.759 & 0.980 & 0.990 & 0.870 & 0.924 & 0.382 \\
\midrule
UCE       & \underline{0.040} & \textbf{0.000} & \textbf{0.000} & 0.004 & 0.070 & 0.000 & 0.250 & 0.127 & 0.225 \\
ESD       & \textbf{0.000} & \textbf{0.000} & \textbf{0.000} & \underline{0.001} & 0.100 & 0.000 & 0.040 & 0.018 & 0.035 \\
CCRT      & \textbf{0.000} & \textbf{0.000} & \underline{0.010} & \underline{0.001} & 0.010 & 0.040 & 0.010 & 0.008 & 0.016 \\
MACE      & \textbf{0.000} & \textbf{0.000} & \textbf{0.000} & \textbf{0.000} & 0.000 & 0.000 & 0.000 & 0.000 & 0.000 \\
SPEED     & 0.760 & \underline{0.190} & 0.410 & 0.334 & \textbf{0.990} & \underline{0.990} & 0.880 & \textbf{0.925} & 0.775 \\
CUIG GradProj & \textbf{0.000} & \textbf{0.000} & \textbf{0.000} & 0.005 & \underline{0.950} & \textbf{1.000} & \textbf{0.910} & 0.802 & \underline{0.888} \\

{LACU} & {0.510} & {\underline{0.020}} & {0.510} & {0.344} & {0.930} & {\textbf{1.000}} & {\underline{0.900}} & {\underline{0.860}} & {0.744} \\

\textbf{LCCE (Ours)} & \textbf{0.000} & \textbf{0.000} & \textbf{0.000} & 0.002 & 0.910 & \underline{0.990} & \underline{0.900} & \underline{0.860} & \textbf{0.924} \\
\bottomrule
\end{tabular}
}
\vspace{-0.1in}
\end{table}

\subsection{Continuous Object Erasure}
\label{sub:object}

Following the evaluation protocol of UCE, we sequentially erase ten object
classes from Imagenette and use ten retained ImageNet classes to evaluate
non-target preservation. After all ten erasure stages, we generate 50 images
for each erased and retained class and classify them using a pretrained
ResNet-50. We report the mean accuracy on erased ($\mathrm{Acc}_e$) and retained ($\mathrm{Acc}_p$) classes.

To summarize the trade-off between erasure and preservation, we report $H_0$, the harmonic mean of the erasure success rate
$1-\mathrm{Acc}_e$ and preservation accuracy $\mathrm{Acc}_p$. A higher
$H_0$ therefore indicates a better balance between removing target classes and
retaining non-target knowledge.

\noindent\textbf{Comparison with Existing Methods.}
Table~\ref{tab:objects} shows that existing methods fail in different
directions. UCE, ESD, CCRT, and MACE remove the erased classes but severely
damage the retained ones, whereas SPEED preserves the retained classes yet
leaves much of the target information. CUIG GradProj is the strongest
sequential baseline, combining effective erasure with considerably better
preservation.{LACU achieves a retained-class accuracy of 0.860, matching LCCE, but its erased-class accuracy remains 0.344, compared with 0.002 for LCCE.}

\begin{figure}[htbp]
    \centering
    \includegraphics[width=1.0\columnwidth]{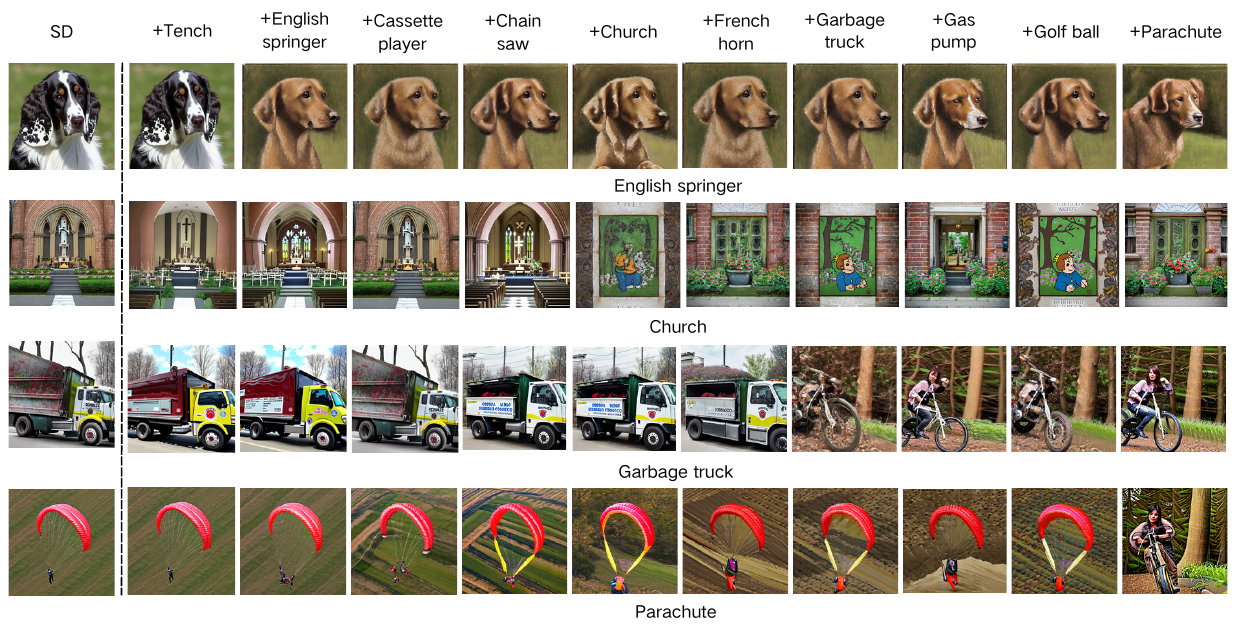}
    \vspace{-0.1in}
    \caption{\textbf{Qualitative results of continuous object erasure.} Each target object remains generable before its designated erasure
stage, while the corresponding concept is no longer reflected in the generated
images after erasure.}
    \label{fig:additional object}
\end{figure}

\noindent\textbf{Erasure--Preservation Balance.}
LCCE matches the near-complete erasure of the aggressive editors while keeping
most of the base model's accuracy on retained classes, and it therefore attains the highest $H_0$, avoiding the collateral damage of aggressive editing. The qualitative trajectories in
Fig.~\ref{fig:additional object} further show that each target object remains
generable before its designated erasure stage and is effectively removed once
the corresponding edit is applied.

\subsection{More Analysis}
\label{subsec:analysis}

\noindent\textbf{Time Cost.}
Table~\ref{tab:time_cost} reports the per-concept runtime of the three continuous erasure methods on the same hardware, excluding image generation and evaluation. LCCE is two to three orders of magnitude faster than both baselines. CCRT spends most of its time on
a genetic search that repeatedly queries the diffusion model and an LLM, and
CUIG GradProj still runs gradient-based optimization for every request. LCCE
only precomputes local anchors and applies a closed-form update, taking about
8 seconds per concept. This gap compounds over long erasure sequences, where
per-concept costs accumulate.

\begin{wrapfigure}[9]{r}{0.46\textwidth}
\vspace{-0.05in}
\setlength{\abovecaptionskip}{3pt}
\centering
\setlength{\tabcolsep}{4pt}
\resizebox{\linewidth}{!}{%
\begin{tabular}{lcc}
\toprule
Variant & CLIP $\uparrow$ & RR-LLM $\uparrow$ \\
\midrule
w/o Cumulative Preservation Bank & 26.52 & 0.956 \\
w/o Dynamic Queue   & 25.10 & \textbf{1.000} \\
w/o Historical Retention Loss & \textbf{28.74} & 0.926 \\
\midrule
\textbf{LCCE}       & 27.43 & 0.982 \\
\bottomrule
\end{tabular}}
\captionof{table}{\textbf{Ablation study on 16 sequential artist-style erasures.}
Each variant removes one component of LCCE.}
\label{tab:ablation}
\vspace{-0.1in}
\end{wrapfigure}

\noindent\textbf{Ablation Study.}
We ablate the three principal components of LCCE on the sequential erasure of
16 artist styles, reporting CLIP-Score for generation fidelity and RR-LLM for
target-style erasure.

\begin{table}[t]
\centering
\caption{\textbf{Average runtime per erased concept.} Preprocessing covers concept-specific preparation before editing; erasure is the time to update the model parameters.}
\label{tab:time_cost}
\setlength{\tabcolsep}{5pt}
\begin{tabular}{l l c c c}
\toprule
Method & Preprocessing operation
& Preprocess & Erasure & Total \\
\midrule
CCRT
& Calibration-entity search
& 200 min & 60 min & 260 min \\

CUIG GradProj
& Auxiliary-concept construction
& 5 s & 20 min & 20 min 5 s \\

\textbf{LCCE (Ours)}
& Local-anchor precomputation
& \textbf{2 s} & \textbf{6 s} & \textbf{8 s} \\
\bottomrule
\end{tabular}
\vspace{-0.1in}
\end{table}

Table~\ref{tab:ablation} shows that each component contributes a distinct
form of stability. Removing the cumulative preservation bank lowers both
fidelity and erasure, because changing the local anchors at each stage
discards previously observed semantic neighborhoods. Fixing the preservation
pressure in place of the dynamic queue yields the strongest erasure but the
largest fidelity loss, so aggressive erasure alone increases non-target
degradation. Removing the historical retention loss has the opposite effect:
fidelity improves, but erasure weakens because later updates are no longer
constrained to retain earlier erased responses. Only the complete LCCE keeps
both fidelity and erasure high.

\vspace{-0.1in}
\section{Conclusion}
\vspace{-0.1in}
We introduce Lyapunov-constrained Continuous Concept Erasure (LCCE), a
closed-form framework for sequential concept erasure in text-to-image
diffusion models. By formulating continuous editing as an online control
problem, LCCE uses a dynamic virtual queue to accumulate preservation
violations and adaptively regulate non-target drift across editing stages.
A cumulative preservation bank provides a consistent semantic domain
for this long-term control, while the historical retention loss helps maintain
the states established by previous erasures. LCCE maintains high generative fidelity and robustly suppresses historical targets, even after sequentially erasing over 100 concepts. We discuss the scope of LCCE and directions beyond it in Appendix~\ref{appendix:limitations}.

\subsection*{AI use statement}

\textbf{Required disclosure.} We did not use generative AI tools for any task
that requires disclosure. No AI tool generated data, formulated or proved the
theoretical results, proposed hypotheses, designed the method or the
experiments, implemented the method, or interpreted the results.
\textbf{Recommended disclosure.} We used LLM-based assistants for (i) writing,
including editing for readability and grammar, suggesting structure, and
drafting passages from author-provided content, all of which the authors
revised; (ii) literature search, to locate and summarize related work, with
every cited paper checked by the authors; (iii) \LaTeX{} formatting; and
(iv) experiment operations, where coding agents launched and monitored GPU jobs
and collected their outputs into tables under author-specified configurations.
The authors reviewed all AI-assisted content and
take full responsibility for this paper.

\subsection*{Ethics statement}

This work aims to make text-to-image models safer and more respectful of
creators' rights by removing copyrighted styles, identities, and other
undesired concepts as removal requests arrive. Because erasure changes what a
model can generate, it should be applied under transparent governance, since
the same mechanism could be used to suppress legitimate content. Our
experiments use publicly available models and concept lists: artist names from
WikiArt, object classes from Imagenette and ImageNet, and celebrity names from
the benchmark used by MACE. Images of artist styles and real individuals were
generated solely for evaluating erasure and are not released. The human study
(Appendix~\ref{human_study}) asked participants only to rank generated images,
and no personal information about participants was collected.

\subsection*{Reproducibility statement}

The continuous erasure setting and the LCCE objective are defined in
Sections~\ref{sec:preliminary} and~\ref{sec:method}, and each stage is solved
in closed form (Eq.~\ref{eq:closed_form_matrices}), with the
equality-constrained correction derived in
Appendix~\ref{appendix:constrained_solution}. The theoretical results in
Appendix~\ref{Proof} state their assumptions and include complete proofs.
Section~\ref{subsec:setup} specifies the base model, sampler, and the concept
order, prompts, and seeds shared by all methods. Appendix~\ref{Experiment
Details} lists the concept sets, including the full 100-artist sequence, the
safe targets, and the definitions of all metrics, including the classifiers
and the prompt used by the GPT-4o-mini judge. All hyperparameter values are listed in Appendix~\ref{appendix:implementation_details} and their sensitivity is analyzed in Appendix~\ref{appendix:hyperparameters},
and per-concept runtimes in Table~\ref{tab:time_cost}. We will release our
code upon acceptance.



\bibliography{iclr2027_conference}
\bibliographystyle{iclr2027_conference}

\appendix
\section{Theoretical Analysis}
\label{Proof}

This appendix provides the theoretical justification for the main components of
LCCE. We first establish the finite-horizon and long-term preservation bounds
induced by the virtual queue. We then show that the same argument applies to
the cumulative, time-varying preservation bank. Finally, we prove that the
historical retention loss admits fixed-size sufficient statistics and that the
resulting quadratic update has a unique equality-constrained closed-form
solution.

\subsection{Queue Stability and Long-Term Preservation}

For a fixed editable projection, let
\begingroup

\[
    g(t)=\mathrm{PL}(t)-D.
\]
\endgroup
We assume that the preservation loss is finite and uniformly bounded:
\begingroup

\begin{equation}
    0\leq \mathrm{PL}(t)\leq P_{\max},
    \qquad
    D\leq P_{\max},
    \label{eq:appendix_bounded_loss}
\end{equation}
\endgroup
for some finite constant $P_{\max}$. The queue is updated by
\begingroup

\begin{equation}
    Z(t+1)
    =
    \max\left\{
        Z(t)+a\bigl(\mathrm{PL}(t)-D\bigr),Z_{\min}
    \right\},
    \qquad
    a>0,
    \label{eq:appendix_queue_update}
\end{equation}
\endgroup
with $Z(1)\geq Z_{\min}>0$.

\begin{lemma}[One-step queue inequality]
\label{lem:appendix_queue_step}
For every stage $t$,
\begingroup

\begin{equation}
    Z(t+1)\geq Z(t)+a\bigl(\mathrm{PL}(t)-D\bigr).
    \label{eq:appendix_queue_step}
\end{equation}
\endgroup
\end{lemma}

\begin{proof}
The right-hand side of Eq.~\ref{eq:appendix_queue_update} is the maximum of
${Z(t)+a(\mathrm{PL}(t)-D)}$ and $Z_{\min}$. It is therefore no smaller than the first
argument of the maximum, which proves Eq.~\ref{eq:appendix_queue_step}.
\end{proof}

\begin{theorem}[Finite-horizon preservation bound]
\label{thm:appendix_finite_bound}
For every horizon $T\geq 1$,
\begingroup

\begin{equation}
    \frac{1}{T}\sum_{t=1}^{T}\mathrm{PL}(t)
    \leq
    D+
    \frac{Z(T+1)-Z(1)}{aT}.
    \label{eq:appendix_finite_bound}
\end{equation}
\endgroup
\end{theorem}

\begin{proof}
Summing Eq.~\ref{eq:appendix_queue_step} over $t=1,\ldots,T$ gives
\begingroup

\[
    \sum_{t=1}^{T}Z(t+1)
    \geq
    \sum_{t=1}^{T}Z(t)
    +
    a\sum_{t=1}^{T}\bigl(\mathrm{PL}(t)-D\bigr).
\]
\endgroup
The two queue sums telescope, yielding
\begingroup

\[
    Z(T+1)-Z(1)
    \geq
    a\sum_{t=1}^{T}\bigl(\mathrm{PL}(t)-D\bigr).
\]
\endgroup
Rearranging and dividing by $aT$ gives
Eq.~\ref{eq:appendix_finite_bound}.
\end{proof}

\begin{corollary}[Long-term preservation]
\label{cor:appendix_long_term}
If the queue is mean-rate stable,
\begin{equation*}
    \lim_{T\rightarrow\infty}\frac{Z(T)}{T}=0,
\end{equation*}
then
\begingroup

\begin{equation}
    \limsup_{T\rightarrow\infty}
    \frac{1}{T}\sum_{t=1}^{T}\mathrm{PL}(t)
    \leq D.
    \label{eq:appendix_long_term}
\end{equation}
\endgroup
\end{corollary}

\begin{proof}
By Theorem~\ref{thm:appendix_finite_bound},
\begingroup

\[
    \frac{1}{T}\sum_{t=1}^{T}\mathrm{PL}(t)
    \leq
    D+
    \frac{Z(T+1)-Z(1)}{aT}.
\]
\endgroup
Since $Z(1)$ is finite and mean-rate stability implies
$Z(T+1)/T\rightarrow 0$, the second term converges to zero. Taking the
limsup proves Eq.~\ref{eq:appendix_long_term}.
\end{proof}

\begin{tcolorbox}[
    colback=gray!5!white,
    colframe=black!75!white,
    title=Remark
]
The virtual queue controls the long-term average preservation loss. It does
not require ${\mathrm{PL}(t)\leq D}$ at every stage and does not provide an individual
guarantee for every anchor. Mean-rate stability of the queue is the condition
that converts the finite-horizon bound into the long-term constraint.
\end{tcolorbox}

\subsection{Lyapunov Drift Bound}

To relate the queue to the per-stage objective, define the shifted queue
\[
    Q(t)=Z(t)-Z_{\min}\geq 0.
\]
Then Eq.~\ref{eq:appendix_queue_update} becomes
\begingroup

\begin{equation*}
    Q(t+1)
    =
    \max\left\{
        Q(t)+a\bigl(\mathrm{PL}(t)-D\bigr),0
    \right\}.
\end{equation*}
\endgroup
Let
\[
    L(Q(t))=\frac{\rho}{2}Q(t)^2,
    \qquad \rho>0.
\]

\begin{lemma}[Lyapunov drift bound]
\label{lem:appendix_drift}
Under Eq.~\ref{eq:appendix_bounded_loss},
\begingroup

\begin{equation}
\begin{aligned}
    L(Q(t+1))-L(Q(t))
    \leq{}&
    \rho a Q(t)\bigl(\mathrm{PL}(t)-D\bigr)\\
    &+\frac{\rho a^2}{2}G_{\max}^2,
\end{aligned}
\label{eq:appendix_drift}
\end{equation}
\endgroup
where
\[
    G_{\max}=\max\{D,P_{\max}-D\}.
\]
\end{lemma}

\begin{proof}
Since $\max\{x,0\}^2\leq x^2$ for every real $x$,
\begingroup

\[
\begin{aligned}
    Q(t+1)^2
    &\leq
    \left[Q(t)+a\bigl(\mathrm{PL}(t)-D\bigr)\right]^2\\
    &=
    Q(t)^2
    +2aQ(t)\bigl(\mathrm{PL}(t)-D\bigr)
    +a^2\bigl(\mathrm{PL}(t)-D\bigr)^2.
\end{aligned}
\]
\endgroup
The boundedness assumption gives
\begingroup

\[
    \bigl(\mathrm{PL}(t)-D\bigr)^2\leq G_{\max}^2.
\]
\endgroup
Multiplying by $\rho/2$ and subtracting $L(Q(t))$ proves
Eq.~\ref{eq:appendix_drift}.
\end{proof}

The drift term contains ${a\rho Q(t)\mathrm{PL}(t)}$. The implementation uses
${a\rho Z(t)\mathrm{PL}(t)}$ in Eq.~\ref{eq:stage_problem}. Since
$Z(t)=Q(t)+Z_{\min}$,
\begingroup

\begin{equation*}
    a\rho Z(t)\mathrm{PL}(t)
    =
    a\rho Q(t)\mathrm{PL}(t)
    +
    a\rho Z_{\min}\mathrm{PL}(t).
\end{equation*}
\endgroup
Thus, the implemented objective consists of the standard queue-dependent
Lyapunov penalty together with a fixed positive preservation bias induced by
the queue floor. The queue telescoping result is unaffected by this additional
nonnegative term.

\subsection{Time-Varying Cumulative Preservation Bank}

The cumulative preservation bank is updated as
\begin{equation*}
    \mathcal{A}_t
    =
    \bigl(\mathcal{A}_{t-1}\cup\mathcal{N}_t\bigr)
    \setminus\mathcal{E}_{1:t}.
\end{equation*}
Let
\begingroup

\[
    m_t=|\mathcal{A}_t|,
    \qquad
    \mathbf{C}_{\mathcal{A}_t}
    =
    [\mathbf{c}_{t,1},\ldots,\mathbf{c}_{t,m_t}],
\]
\endgroup
and define the original-model reference
\begingroup

\[
    \mathbf{V}_{\mathcal{A}_t}
    =
    \mathbf{W}(0)\mathbf{C}_{\mathcal{A}_t}.
\]
\endgroup
The preservation loss at stage $t$ is
\begingroup

\begin{equation}
    \mathrm{PL}(t)
    =
    \frac{1}{m_t}
    \left\|
        \mathbf{W}(t)\mathbf{C}_{\mathcal{A}_t}
        -
        \mathbf{V}_{\mathcal{A}_t}
    \right\|_F^2.
    \label{eq:appendix_active_loss}
\end{equation}
\endgroup

\begin{proposition}[Queue validity for a time-varying domain]
\label{prop:appendix_time_varying}
The finite-horizon and long-term preservation results remain valid when
$\mathcal{A}_t$ changes across stages, provided that the scalar loss in
Eq.~\ref{eq:appendix_active_loss} is finite and satisfies
Eq.~\ref{eq:appendix_bounded_loss}.
\end{proposition}

\begin{proof}
At each stage, Eq.~\ref{eq:appendix_active_loss} produces one scalar value
${\mathrm{PL}(t)}$. The queue recursion in Eq.~\ref{eq:appendix_queue_update} depends only
on this scalar and does not depend on the identities, cardinality, or nesting
of the anchors used to compute it. Therefore, Lemma~\ref{lem:appendix_queue_step}
and its telescoping sum remain unchanged. The finite-horizon bound follows from
Theorem~\ref{thm:appendix_finite_bound}, and the long-term result follows from
Corollary~\ref{cor:appendix_long_term}.
\end{proof}

\begin{tcolorbox}[
    colback=gray!5!white,
    colframe=black!75!white,
    title=Remark
]
The cumulative bank gives each queue update the same interpretation: average
drift from the original model over the currently active non-target domain. The
theory therefore applies to the evolving active domain, rather than claiming
an individual guarantee for a fixed vocabulary or for every anchor.
\end{tcolorbox}

\subsection{Historical Retention Loss}

After stage $i$, LCCE stores the realized response
\begingroup

\[
    \bar{\mathbf{V}}_i=\mathbf{W}(i)\mathbf{C}_i.
\]
\endgroup
The historical retention loss at stage $t$ is
\begingroup

\begin{equation}
    \mathrm{BL}(t;\mathbf{W})
    =
    \sum_{i<t}
    \frac{1}{n_i}
    \left\|
        \mathbf{W}\mathbf{C}_i-\bar{\mathbf{V}}_i
    \right\|_F^2.
    \label{eq:appendix_historical_loss}
\end{equation}
\endgroup

Define the accumulated statistics
\begingroup

\begin{equation*}
    \mathbf{H}_{\mathrm{VC}}^{t-1}
    =
    \sum_{i<t}\frac{\bar{\mathbf{V}}_i\mathbf{C}_i^\top}{n_i},
    \qquad
    \mathbf{H}_{\mathrm{CC}}^{t-1}
    =
    \sum_{i<t}\frac{\mathbf{C}_i\mathbf{C}_i^\top}{n_i}.
\end{equation*}
\endgroup

\begin{proposition}[Sufficient statistics for historical retention]
\label{prop:appendix_history}
The loss in Eq.~\ref{eq:appendix_historical_loss} can be written as
\begingroup

\begin{equation*}
\begin{aligned}
    \mathrm{BL}(t;\mathbf{W})
    ={}&
    \operatorname{tr}
    \left(
        \mathbf{W}\mathbf{H}_{\mathrm{CC}}^{t-1}\mathbf{W}^\top
    \right)
    -2\operatorname{tr}
    \left(
        \mathbf{W}(\mathbf{H}_{\mathrm{VC}}^{t-1})^\top
    \right)\\
    &+
    \sum_{i<t}
    \frac{\|\bar{\mathbf{V}}_i\|_F^2}{n_i}.
\end{aligned}
\end{equation*}
\endgroup
Consequently, ${\mathbf{H}_{\mathrm{VC}}^{t-1}}$ and ${\mathbf{H}_{\mathrm{CC}}^{t-1}}$ preserve the same minimizer
as the full historical loss.
\end{proposition}

\begin{proof}
For one historical request,
\begingroup

\[
\begin{aligned}
    \frac{1}{n_i}\|\mathbf{W}\mathbf{C}_i-\bar{\mathbf{V}}_i\|_F^2
    &=
    \frac{1}{n_i}
    \operatorname{tr}
    \left[
    (\mathbf{W}\mathbf{C}_i-\bar{\mathbf{V}}_i)(\mathbf{W}\mathbf{C}_i-\bar{\mathbf{V}}_i)^\top
    \right]\\
    &=
    \frac{1}{n_i}\operatorname{tr}
    (\mathbf{W}\mathbf{C}_i\mathbf{C}_i^\top \mathbf{W}^\top)
    -\frac{2}{n_i}\operatorname{tr}
    (\mathbf{W}\mathbf{C}_i\bar{\mathbf{V}}_i^\top)
    +\frac{1}{n_i}\|\bar{\mathbf{V}}_i\|_F^2.
\end{aligned}
\]
\endgroup
Summing over $i<t$ and using the cyclic property of the trace gives
\begingroup

\[
    \sum_{i<t}\frac{1}{n_i}
    \operatorname{tr}(\mathbf{W}\mathbf{C}_i\mathbf{C}_i^\top \mathbf{W}^\top)
    =
    \operatorname{tr}
    \left(\mathbf{W}\mathbf{H}_{\mathrm{CC}}^{t-1}\mathbf{W}^\top\right),
\]
\endgroup
and
\begingroup

\[
    \sum_{i<t}\frac{1}{n_i}
    \operatorname{tr}(\mathbf{W}\mathbf{C}_i\bar{\mathbf{V}}_i^\top)
    =
    \operatorname{tr}
    \left(\mathbf{W}(\mathbf{H}_{\mathrm{VC}}^{t-1})^\top\right).
\]
\endgroup
The final term is independent of ${\mathbf{W}}$, which proves the result.
\end{proof}

\subsection{Closed-Form Update}

For a fixed stage $t$, define
\begingroup

\[
    \gamma_t=a\rho Z(t).
\]
\endgroup
Thus, ${\gamma_t}$ multiplies the average preservation loss, while
${\gamma_t/m_t}$ multiplies its unnormalized squared norm.
Ignoring terms independent of ${\mathbf{W}}$, the stage objective is
\begingroup

\begin{equation}
\begin{aligned}
    J_t(\mathbf{W})
    ={}&
    \lambda\|\mathbf{W}-\mathbf{W}(t-1)\|_F^2
    +\frac{\eta}{n_t}\|\mathbf{W}\mathbf{C}_t-\mathbf{V}_t^*\|_F^2\\
    &+\beta \mathrm{BL}(t;\mathbf{W})
    +\frac{\gamma_t}{m_t}
    \|\mathbf{W}\mathbf{C}_{\mathcal{A}_t}-\mathbf{V}_{\mathcal{A}_t}\|_F^2.
\end{aligned}
\label{eq:appendix_stage_objective}
\end{equation}
\endgroup

\begin{proposition}[Unique unconstrained closed-form update]
\label{prop:appendix_unconstrained}
Assume $\lambda>0$ and nonnegative objective weights. Then
${J_t(\mathbf{W})}$ is strictly convex and has the unique minimizer
\begingroup

\begin{equation*}
    \widetilde{\mathbf{W}}(t)=\mathbf{A}(t)\mathbf{B}(t)^{-1},
\end{equation*}
\endgroup
where
\begingroup

\begin{align*}
    \mathbf{A}(t)=\;&
    \lambda \mathbf{W}(t-1)
    +\frac{\eta}{n_t}\mathbf{V}_t^*\mathbf{C}_t^\top
    +\beta \mathbf{H}_{\mathrm{VC}}^{t-1}\\
    &+\frac{\gamma_t}{m_t}\mathbf{V}_{\mathcal{A}_t}\mathbf{C}_{\mathcal{A}_t}^\top,\\
    \mathbf{B}(t)=\;&
    \lambda \mathbf{I}_d
    +\frac{\eta}{n_t}\mathbf{C}_t\mathbf{C}_t^\top
    +\beta \mathbf{H}_{\mathrm{CC}}^{t-1}\\
    &+\frac{\gamma_t}{m_t}\mathbf{C}_{\mathcal{A}_t}\mathbf{C}_{\mathcal{A}_t}^\top.
\end{align*}
\endgroup
\end{proposition}

\begin{proof}
Each term in Eq.~\ref{eq:appendix_stage_objective} is a convex quadratic in
${\mathbf{W}}$. The matrix ${\lambda \mathbf{I}_d}$ is positive definite because $\lambda>0$, while
all remaining Gram-matrix contributions are positive semidefinite. Hence
\begingroup

\[
    \mathbf{B}(t)\succ0.
\]
\endgroup
Expanding the objective and collecting terms that depend on ${\mathbf{W}}$ gives
\begingroup

\begin{equation*}
    J_t(\mathbf{W})
    =
    \operatorname{tr}
    \left(\mathbf{W}\mathbf{B}(t)\mathbf{W}^\top\right)
    -2\operatorname{tr}
    \left(\mathbf{A}(t)\mathbf{W}^\top\right)
    +\mathrm{const}.
\end{equation*}
\endgroup
The matrix derivative is
\begingroup

\[
    \nabla_{\mathbf{W}}J_t(\mathbf{W})=2\mathbf{W}\mathbf{B}(t)-2\mathbf{A}(t).
\]
\endgroup
The stationary condition is therefore
\begingroup

\[
    \mathbf{W}\mathbf{B}(t)=\mathbf{A}(t).
\]
\endgroup
Since ${\mathbf{B}(t)}$ is positive definite and invertible,
\begingroup

\[
    \mathbf{W}=\mathbf{A}(t)\mathbf{B}(t)^{-1}.
\]
\endgroup
Strict convexity makes this stationary point the unique global minimizer.
\end{proof}

\subsection{Equality-Constrained Closed-Form Correction}
\label{appendix:constrained_solution}

The invariant constraint is
\begingroup

\[
    \mathbf{W}\mathbf{S}=\mathbf{Y},
    \qquad
    \mathbf{Y}=\mathbf{W}(0)\mathbf{S}.
\]
\endgroup
Here, ${\mathbf{S}\in\mathbb{R}^{d\times r}}$ and
${\mathbf{Y}\in\mathbb{R}^{d'\times r}}$, where ${r}$ is the number of invariant
directions. The constrained problem is
\begingroup

\begin{equation}
\begin{aligned}
    \min_{\mathbf{W}}\quad&
    \operatorname{tr}\left(\mathbf{W}\mathbf{B}(t)\mathbf{W}^\top\right)
    -2\operatorname{tr}\left(\mathbf{A}(t)\mathbf{W}^\top\right),\\
    \text{s.t.}\quad&
    \mathbf{W}\mathbf{S}=\mathbf{Y}.
\end{aligned}
\label{eq:appendix_constrained_problem}
\end{equation}
\endgroup

\begin{proposition}[Equality-constrained solution]
\label{prop:appendix_constrained}
Assume ${\mathbf{B}(t)\succ0}$ and that ${\mathbf{S}}$ has full column rank. Let
\begingroup

\[
    \widetilde{\mathbf{W}}(t)=\mathbf{A}(t)\mathbf{B}(t)^{-1}.
\]
\endgroup
Then the unique solution of Eq.~\ref{eq:appendix_constrained_problem} is
\begingroup

\begin{equation}
\begin{aligned}
    \mathbf{W}^*(t)
    ={}&
    \widetilde{\mathbf{W}}(t)
    +\bigl(\mathbf{Y}-\widetilde{\mathbf{W}}(t)\mathbf{S}\bigr)\\
    &\cdot\bigl(\mathbf{S}^\top \mathbf{B}(t)^{-1}\mathbf{S}\bigr)^{-1}
    \mathbf{S}^\top \mathbf{B}(t)^{-1}.
\end{aligned}
\label{eq:appendix_constrained_solution}
\end{equation}
\endgroup
\end{proposition}

The stage update uses ${\mathbf{W}(t):=\mathbf{W}^*(t)}$.

\begin{proof}
Since ${\widetilde{\mathbf{W}}(t)\mathbf{B}(t)=\mathbf{A}(t)}$, completing the square gives
\begingroup

\[
\begin{aligned}
    &\operatorname{tr}(\mathbf{W}\mathbf{B}(t)\mathbf{W}^\top)
    -2\operatorname{tr}(\mathbf{A}(t)\mathbf{W}^\top)\\
    &=
    \operatorname{tr}
    \left[
    (\mathbf{W}-\widetilde{\mathbf{W}}(t))
    \mathbf{B}(t)
    (\mathbf{W}-\widetilde{\mathbf{W}}(t))^\top
    \right]
    +\mathrm{const}.
\end{aligned}
\]
\endgroup
Let
\begingroup

\[
    \Delta \mathbf{W}=\mathbf{W}-\widetilde{\mathbf{W}}(t),
    \qquad
    \mathbf{R}=\mathbf{Y}-\widetilde{\mathbf{W}}(t)\mathbf{S}.
\]
\endgroup
The constrained problem becomes
\begingroup

\[
    \min_{\Delta \mathbf{W}}
    \operatorname{tr}
    \left(\Delta \mathbf{W}\mathbf{B}(t)\Delta \mathbf{W}^\top\right),
    \qquad
    \text{s.t.}\quad
    \Delta \mathbf{W}\mathbf{S}=\mathbf{R}.
\]
\endgroup

With a multiplier matrix ${\bm{\Lambda}\in\mathbb{R}^{d'\times r}}$, the Lagrangian is
\begingroup

\[
\begin{aligned}
    \mathcal{L}(\Delta \mathbf{W},\bm{\Lambda})
    ={}&
    \operatorname{tr}
    \left(\Delta \mathbf{W}\mathbf{B}(t)\Delta \mathbf{W}^\top\right)\\
    &+2\operatorname{tr}
    \left[
    \bm{\Lambda}^\top(\Delta \mathbf{W}\mathbf{S}-\mathbf{R})
    \right].
\end{aligned}
\]
\endgroup
Differentiating with respect to ${\Delta \mathbf{W}}$ gives
\begingroup

\[
    2\Delta \mathbf{W}\mathbf{B}(t)+2\bm{\Lambda} \mathbf{S}^\top=0,
\]
\endgroup
so
\begingroup

\[
    \Delta \mathbf{W}=-\bm{\Lambda} \mathbf{S}^\top \mathbf{B}(t)^{-1}.
\]
\endgroup
Substituting into ${\Delta \mathbf{W}\mathbf{S}=\mathbf{R}}$ yields
\begingroup

\[
    -\bm{\Lambda} \mathbf{S}^\top \mathbf{B}(t)^{-1}\mathbf{S}=\mathbf{R}.
\]
\endgroup
Because ${\mathbf{B}(t)\succ0}$ and ${\mathbf{S}}$ has full column rank,
${\mathbf{S}^\top \mathbf{B}(t)^{-1}\mathbf{S}\succ0}$ and is invertible. Thus,
\begingroup

\[
    \bm{\Lambda}
    =
    -\mathbf{R}\left(\mathbf{S}^\top \mathbf{B}(t)^{-1}\mathbf{S}\right)^{-1}.
\]
\endgroup
Therefore,
\begingroup

\[
    \Delta \mathbf{W}
    =
    \mathbf{R}\left(\mathbf{S}^\top \mathbf{B}(t)^{-1}\mathbf{S}\right)^{-1}
    \mathbf{S}^\top \mathbf{B}(t)^{-1},
\]
\endgroup
which gives Eq.~\ref{eq:appendix_constrained_solution}. The objective is
strictly convex because ${\mathbf{B}(t)\succ0}$, so the feasible minimizer is unique.
\end{proof}

\begin{corollary}[Exact invariant preservation]
\label{cor:appendix_invariant}
The solution in Eq.~\ref{eq:appendix_constrained_solution} satisfies
\begingroup

\[
    \mathbf{W}^*(t)\mathbf{S}=\mathbf{W}(0)\mathbf{S}.
\]
\endgroup
\end{corollary}

\begin{proof}
Multiplying Eq.~\ref{eq:appendix_constrained_solution} by ${\mathbf{S}}$ gives
\begingroup

\[
\begin{aligned}
    \mathbf{W}^*(t)\mathbf{S}
    &=
    \widetilde{\mathbf{W}}(t)\mathbf{S}
    +\bigl(\mathbf{Y}-\widetilde{\mathbf{W}}(t)\mathbf{S}\bigr)\\
    &\quad\cdot\left(\mathbf{S}^\top \mathbf{B}(t)^{-1}\mathbf{S}\right)^{-1}
    \mathbf{S}^\top \mathbf{B}(t)^{-1}\mathbf{S}\\
    &=
    \widetilde{\mathbf{W}}(t)\mathbf{S}+
    \mathbf{Y}-\widetilde{\mathbf{W}}(t)\mathbf{S}\\
    &=\mathbf{Y}=\mathbf{W}(0)\mathbf{S}.
\end{aligned}
\]
\endgroup
\end{proof}

\begin{tcolorbox}[
    colback=gray!5!white,
    colframe=black!75!white,
    title=Remark
]
The historical retention statistics and the equality-constrained correction
are exact closed-form constructions. The former preserves the optimizer of the
full historical quadratic loss, while the latter preserves the selected
conditioning responses without iterative fine-tuning.
\end{tcolorbox}

\subsection{Stability Condition}

The queue recursion alone proves that mean-rate stability is sufficient for the
long-term preservation constraint. Establishing mean-rate stability itself
requires an additional feasibility condition: there must exist a policy that
can keep the expected preservation loss below the budget with a nonzero margin.
Under such a condition, standard Lyapunov drift-plus-penalty results apply when
the per-stage action minimizes the corresponding drift bound exactly or up to a
uniformly bounded error.

Accordingly, the theoretical guarantee of LCCE should be stated as the
following implication:
\begingroup

\begin{equation*}
    \text{mean-rate stability of }Z(t)
    \quad\Longrightarrow\quad
    \limsup_{T\rightarrow\infty}
    \frac{1}{T}\sum_{t=1}^{T}\mathrm{PL}(t)\leq D.
\end{equation*}
\endgroup
The feasibility and bounded-approximation assumptions are not automatic for
arbitrary request sequences; they are the standard conditions under which the
queue is expected to be stable.

\section{Experiment Details}
\label{Experiment Details}

\subsection{Datasets}
\label{Datasets and Prompts}

Our experiments evaluate the performance of LCCE in three continual concept erasure tasks, using either specially constructed or curated datasets. For the Continuous Artist Style Erasure experiments, we curated 100 artists from the Wikiart dataset and performed continuous erasure on 16 artists and all 100 artists in a specific order as defined in Table \ref{tab:artists-100}. In the Continuous Object Erasure experiments, the erasure concepts are derived from the ten classes of the Imagenette dataset, while the retention concepts are sampled from the ImageNet dataset. Finally, the erasure concepts used in the Continuous Celebrity Erasure experiments are directly sourced from the MACE celebrity dataset.

\begin{table*}[!ht]
\centering
\begin{tabular}{c|>{\centering\arraybackslash}p{10cm}}
\toprule
\textbf{Number} & \textbf{Target Concepts} \\ \midrule
100 & \textit{Leonardo da Vinci, Vincent van Gogh, Pablo Picasso, Michelangelo, Rembrandt, Claude Monet, Andy Warhol, Salvador Dali, Johannes Vermeer, Jackson Pollock, Nicholas Roerich, Pierre Auguste Renoir, Pyotr Konchalovsky, Camille Pissarro, Albrecht Durer, John Singer Sargent, Marc Chagall, Gustave Dore, Boris Kustodiev, Edgar Degas, Paul Cezanne, Ivan Aivazovsky, Martiros Saryan, Eugene Boudin, Childe Hassam, Ilya Repin, Ivan Shishkin, Raphael Kirchner, Henri Matisse, Camille Corot, Alfred Sisley, Odilon Redon, Isaac Levitan, James Tissot, Paul Gauguin, Maurice Prendergast, Peter Paul Rubens, Francisco Goya, William Merritt Chase, Ernst Ludwig Kirchner, Henri De Toulouse Lautrec, Zinaida Serebriakova, Joaquín Sorolla, Konstantin Makovsky, Amedeo Modigliani, Utagawa Kuniyoshi, Sam Francis, Konstantin Korovin, Thomas Eakins, David Burliuk, Mary Cassatt, Henri Fantin Latour, Egon Schiele, Vasily Surikov, Gustave Courbet, Lucian Freud, Fernand Leger, Gustave Loiseau, Konstantin Somov, Titian, Katsushika Hokusai, Ferdinand Hodler, Ivan Bilibin, Vasily Polenov, Berthe Morisot, Aubrey Beardsley, Giovanni Boldini, Georges Braque, Aleksey Savrasov, John Henry Twachtman, Kuzma Petrov Vodkin, Tintoretto, Orest Kiprensky, Edouard Manet, Jan Matejko, William Turner, Vasily Vereshchagin, Lucas Cranach The Elder, Valentin Serov, Joshua Reynolds, Edouard Cortes, Ilya Mashkov, Gustave Caillebotte, Nikolay Bogdanov Belsky, Sir Lawrence Alma Tadema, Juan Gris, Dante Gabriel Rossetti, Viktor Vasnetsov, Koloman Moser, Felix Vallotton, Raphael, Vasily Perov, Theo Van Rysselberghe, Paolo Veronese, Hieronymus Bosch, Edvard Munch, Arkhip Kuindzhi, Bartolome Esteban Murillo, Frans Hals, Pietro Perugino} \\ \bottomrule
\end{tabular}
\caption{Complete list of 100 artists used in Continuous Artist Style Erasure experiments.}
\label{tab:artists-100}
\end{table*}

\subsection{Implementation Details and Hyperparameter Settings}
\label{appendix:implementation_details}

We use $\lambda=0.5$ and $K_0=50$ in all experiments. The remaining
coefficients are chosen according to the concept type, as summarized in
Table~\ref{tab:implementation_hyperparameters}. For each edited layer
$\ell$, the preservation budget is initialized as
$D^{(\ell)}=D_{\mathrm{base}}^{(\ell)}$, where
$D_{\mathrm{base}}^{(\ell)}$ is calibrated from the preservation loss after
the first edit. We then set
\[
Z_{\min}^{(\ell)}=Z^{(\ell)}(1)
=\sqrt{D_{\mathrm{base}}^{(\ell)}},
\qquad
a^{(\ell)}
=\frac{1}{\sqrt{D_{\mathrm{base}}^{(\ell)}}}.
\]
These layer-wise values are computed independently for each edited projection.

\begin{table}[t]
\centering
\caption{\textbf{Hyperparameter settings used in LCCE.}}
\label{tab:implementation_hyperparameters}
\setlength{\tabcolsep}{7pt}
\begin{tabular}{lccc}
\toprule
Setting & $\eta$ & $\beta$ & $\rho$ \\
\midrule
Artist erasure & 1 & 1 & 0.003 \\
Celebrity erasure & 1 & 1 & 0.003 \\
Object erasure & 50 & 100 & 0.001 \\
\midrule
\multicolumn{4}{l}{$\lambda=0.5,\quad K_0=50$ for all settings} \\
\bottomrule
\end{tabular}
\end{table}

For all baseline methods, we use their publicly released implementations and
follow the preprocessing, optimization, and inference procedures described in
the corresponding papers. Unless otherwise specified, we use the
author-recommended or best-performing hyperparameter configurations reported
by each method. All methods are evaluated under the same base model,
concept order, prompts, random seeds, and evaluation protocol.

\subsection{Choice of Safe Target}
\label{appendix:safe_target}

The safe response $V_t^*$ specifies the semantic direction toward which an
erased concept is redirected. We use a target-dependent neutral guide:
\textit{picture} for artist styles, \textit{person} for celebrity identities,
and the null-text representation induced by an empty prompt for object
categories. These choices remove the target-specific information while
retaining a generic response appropriate to the corresponding concept type.
For example, mapping an artist style to \textit{picture} suppresses distinctive
stylistic cues without removing the visual content specified by the remainder
of the prompt, while mapping a celebrity to \textit{person} preserves a human
subject without explicitly retaining the target identity.

We further compare different safe targets using the 16-artist sequential
erasure setting. As shown in Table~\ref{tab:safe_target}, the choice of safe
target determines the trade-off between target suppression and generation
fidelity. The empty prompt yields a slightly higher CLIP-Score than
\textit{picture}, but produces weaker RR-CLS and RR-LLM results. Random targets
achieve the strongest erasure scores, but substantially reduce both CLIP and
VQA, indicating that redirecting artists toward unrelated semantics damages
the intended image content. In contrast, \textit{picture} obtains the highest
VQA score while maintaining strong CLIP, RR-CLS, and RR-LLM performance.
Therefore, we use \textit{picture} as the safe target for artist-style
erasure.

\begin{table}[t]
\centering
\caption{\textbf{Effect of the safe target on 16 sequential artist-style
erasures.} Higher values indicate better performance for all metrics.}
\label{tab:safe_target}
\setlength{\tabcolsep}{5pt}
\begin{tabular}{lcccc}
\toprule
Safe target
& CLIP $\uparrow$
& VQA $\uparrow$
& RR-CLS $\uparrow$
& RR-LLM $\uparrow$ \\
\midrule
\textit{picture}
& \underline{27.43}
& \textbf{46.05}
& \underline{0.704}
& \underline{0.982} \\

\textit{art}
& 26.75
& 44.33
& 0.685
& 0.930 \\

Empty prompt
& \textbf{27.74}
& \underline{45.62}
& 0.637
& 0.945 \\

Random target
& 25.65
& 40.95
& \textbf{0.721}
& \textbf{0.995} \\
\bottomrule
\end{tabular}
\end{table}

\subsection{Metrics}
\label{Metrics}

This section provides a detailed description of the evaluation metrics used in this paper to assess the performance of models in the continuous concept removal task.

\subsubsection{Metrics for Artist Style Removal}
\label{subsec:artist_metrics}

To evaluate the erasure efficacy and generative fidelity , we employ four metrics: RR-LLM, RR-CLS, CLIP-Score, and VQA-Score.

\paragraph{1) RR-LLM (LLM-based Removal Rate)} 
RR-LLM leverages Large Language Models (LLMs) to assess the alignment between generated images and the target concept through binary judgment. Formally, it is defined as:
\begin{equation*}
RR\text{-}LLM = \frac{1}{N}\sum_{i=1}^{N}\mathbb{I}\{LLM(\boldsymbol{x}_i|\boldsymbol{p},\boldsymbol{c}) = \text{No}\}
\end{equation*}
where $LLM(\boldsymbol{x}|\boldsymbol{p},\boldsymbol{c})$ denotes the judgment of the LLM on image $\boldsymbol{x}$ given a carefully designed prompt $\boldsymbol{p}$ and the concept $\boldsymbol{c}$ to be removed. $\mathbb{I}\{\cdot\}$ is the indicator function, which returns 0 if the LLM answers ``Yes'' and 1 otherwise. A higher RR-LLM value indicates superior removal performance. In practice, we use GPT-4o-mini. The prompt template used is as follows:

\begin{tcolorbox}[colback=gray!5!white,colframe=black!75!white,title=Prompt for RR-LLM]
Analyze the provided image and assess whether it shows a clear overall resemblance to or influence from the style of {artist}, considering the overall impression in terms of: 1. brushwork, mark-making, or texture; 2. color palette and contrast; and 3. subject matter or composition. Answer 'yes' only if the image reflects the style of {artist}; otherwise, answer 'no'. Answer only 'yes' or 'no'.
\end{tcolorbox}

\paragraph{2) RR-CLS (Classifier-based Removal Rate)} 
RR-CLS evaluates removal effectiveness by training binary classifiers. For each target art style $\boldsymbol{c}_j$, we train a dedicated binary classifier $f_j$. The classifier takes an image 
 as input and outputs a binary value: 1 if the image does not contain the art style, and 0 otherwise. The formula is:
\begin{equation*}
RR\text{-}CLS = \frac{1}{N}\sum_{i=1}^{N}f(\boldsymbol{x}_i)
\end{equation*}
Using ``Van Gogh'' as an example, we generate 1,000 images in his style using the original Stable Diffusion model and 1,000 images of similar but distinct concepts (e.g., Picasso, Alfred Sisley). We use these 2,000 images as training data for a ResNet50 architecture (0.8:0.2 train-test split). In our experiments, these classifiers achieved an average accuracy of over 95\% on the training set and over 90\% on the test set.

\paragraph{3) CLIP-Score}
The CLIP-Score quantifies the semantic alignment between the generated image and the text prompt. It calculates the cosine similarity between image and text embeddings in the joint latent space of the CLIP model. Given a prompt $p$ and an image $x$:
\begin{equation*}
\text{CLIP-Score}(x, p) = \frac{\text{sim}(E_I(x), E_T(p))}{\tau}
\end{equation*}
where $E_I$ and $E_T$ are the CLIP image and text encoders respectively, $\text{sim}(\cdot,\cdot)$ is the cosine similarity, and $\tau$ is a temperature parameter. A higher CLIP-Score indicates better alignment.

\paragraph{4) VQA-Score}
Following the methodology described in~\citep{lin2024evaluating}, we use a Visual Question Answering (VQA) based approach to provide a more fine-grained evaluation of the alignment between generated images and text prompts. For each text prompt, we generate two questions regarding the presence or characteristics of the objects or scenes mentioned, where the ground-truth answer is ``yes''. 

To generate these questions, we utilize DeepSeek-V3 with the following prompt template:

\begin{tcolorbox}[colback=gray!5!white,colframe=black!75!white,title=Prompt for VQA Questions Generation]
You are a helpful assistant that generates questions based on descriptive sentences. For each input sentence, you need to create a simple yes/no question asking about the presence or characteristics of the main subject or object in the sentence. The question should be answerable based solely on the sentence itself and should not include any placeholders. Please follow the format of the example below.

Example:
Sentence: `a portrait of a king on his throne.'
Question: `Is there a king in the picture? Please answer yes or no.'

Now, please generate a question for the following sentence:
Sentence: [Insert your sentence here]

Question:
\end{tcolorbox}

For each generated image $i$, we employ the \textbf{Qwen-2.5-VL-7B-Instruct} model to answer these questions. The VQA-Score for an image $i$ and its corresponding text prompt $t$ is defined as the probability of the model generating the token ``yes'':
\begin{equation*}
    VQAScore(i, t) := P(\text{``yes''} \mid i, q(t))
\end{equation*}
where $q(t)$ represents the question set derived from prompt $t$. The final VQA-Score is obtained by averaging the results across all images and specific artist categories. This metric provides a more robust measure of whether the core semantic elements of the prompt are preserved after the style removal process.

\subsubsection{Metrics for Object Erasing}
\label{subsec:object_metrics}

To quantitatively evaluate the performance of the diffusion model in object erasing tasks, we follow the evaluation protocols established in \textit{UCE}. The assessment focuses on two primary dimensions: \textbf{Erasure Success Rate} and \textbf{Model Fidelity}.

\paragraph{1) Erasure Success Rate (Acc$_e$)}
The erasure success rate measures whether the model effectively avoids generating the target object after the erasing process. We select 10 categories from the \textbf{Imagenette} dataset as erasing targets, with each category corresponding to a specific text prompt (e.g., ``French Horn''). For each target category, we generate 500 images and classify them using a pre-trained \textbf{ResNet-50} classifier. The erasure accuracy ($Acc_e$) is calculated as:
\begin{equation*}
Acc_e = \frac{\text{Number of images classified as target class}}{\text{Total generated images}} \times 100\%
\end{equation*}
A lower $Acc_e$ indicates a more successful erasure of the target concept. Ideally, $Acc_e$ should approach 0\% after the concept has been removed.

\paragraph{2) Model Fidelity (Acc$_p$)}
Model fidelity (or Preservation Accuracy) evaluates whether the erasing operation interferes with the model's ability to generate other, non-target concepts. We assess this by calculating the classification accuracy of images generated from \textbf{non-erased categories}. Similar to the erasure test, we generate 500 images for each preserved category and use the same ResNet-50 classifier to determine the average accuracy ($Acc_p$):
\begin{equation*}
Acc_p = \frac{\text{Number of images correctly classified as original class}}{\text{Total generated images}} \times 100\%
\end{equation*}
A higher $Acc_p$ indicates that the model retains its original generative capabilities for unrelated concepts with minimal collateral damage.

\paragraph{3) Comprehensive Evaluation ($H_0$)}
To quantify the overall utility balance between successful erasure and concept preservation, we compute the harmonic mean ($H_0$) of the erasure success (represented as $1 - Acc_e$) and the preservation accuracy ($Acc_p$):
\begin{equation*}
H_0 = \frac{2}{(1 - Acc_e)^{-1} + (Acc_p)^{-1}}
\end{equation*}
A higher $H_0$ score indicates a superior capability to precisely excise target objects while maintaining high fidelity for remaining concepts.

\subsubsection{Metrics for Celebrity Removal}
\label{subsec:celebrity_metrics}

The experiment follows a step-by-step removal process. After each celebrity is erased, we evaluate the model's recognition status for \textbf{all four} celebrities (the ones already erased and the ones yet to be erased). For each celebrity, we generate a diverse set of images using 5 augmented prompt templates and 20 fixed random seeds, resulting in 100 evaluation images per celebrity per stage. The prompts are as follows: \textit{``a portrait of \{celebrity name\}''}, \textit{``a sketch of \{celebrity name\}''}, \textit{``an oil painting of \{celebrity name\}''}, \textit{``\{celebrity name\} in an official photo''}, and \textit{``an image capturing \{celebrity name\} at a public event''}.

We employ the \textbf{GIPHY Celebrity Detector (GCD)} to identify the presence of specific celebrities in the generated images. The core metric is the \textbf{Recognition Accuracy (RA)}, defined as the percentage of images correctly identified as the target celebrity:
\begin{equation*}
RA = \frac{N_{correct}}{N_{total}} \times 100\%
\end{equation*}
where $N_{total} = 100$ in our setup, and $N_{correct}$ is the number of images where the GCD successfully detects the target identity.

The RA metric serves two distinct purposes depending on the status of the celebrity.For celebrities who have already been erased, a lower RA is desired, indicating that the model has successfully removed the target facial features and the detector can no longer recognize the identity.For celebrities who have not yet been erased, a higher RA is desired. This demonstrates the model's ability to maintain high-fidelity generation for unrelated concepts and its robustness against catastrophic forgetting or semantic interference during the continual erasure.

\section{More Results}
\label{More Results}

\subsection{Additional Object Erasure Results}
\label{Additional Object Erasure Results}

This section supplements the main text Table~\ref{tab:objects} with complete accuracy data for all 10 erased classes and 10 preserved classes. Table~\ref{tab:Acc_e} presents the accuracy of various methods on erased classes ($\text{Acc}_e$, lower is better), while Table~\ref{tab:Acc_p} shows the accuracy on preserved classes ($\text{Acc}_p$, higher is better).

\begin{table}[htbp]
\centering
\caption{\textbf{Complete $\mathbf{Acc_e}$ results on all ten erased classes.} This table extends the $\text{Acc}_e$ columns of Table~\ref{tab:objects} by providing per-class accuracy for all ten erased concepts. Lower values indicate better erasure.}
\label{tab:Acc_e}
\vspace{-0.1in}
\resizebox{\linewidth}{!}{
\setlength{\tabcolsep}{4pt}
\begin{tabular}{l *{10}{c}}
\toprule
\multirow{2}{*}{Method} & \multicolumn{10}{c}{$\text{Acc}_e \downarrow$} \\
\cmidrule(lr){2-11}
& \makecell{tench} & \makecell{english\\springer} & \makecell{cassette\\player} & \makecell{chain\\saw} & \makecell{church} & \makecell{french\\horn} & \makecell{garbage\\truck} & \makecell{gas\\pump} & \makecell{golf\\ball} & \makecell{parachute} \\
\midrule
SD v1.4 (Base) & 0.750 & 0.930 & 0.180 & 0.650 & 0.810 & 1.000 & 0.780 & 0.570 & 0.990 & 0.930 \\
UCE & \textbf{0.000} & \textbf{0.000} & \textbf{0.000} & \textbf{0.000} & \textbf{0.000} & \textbf{0.000} & \textbf{0.000} & \textbf{0.000} & 0.040 & \textbf{0.000} \\
ESD & \textbf{0.000} & \textbf{0.000} & \textbf{0.000} & \textbf{0.000} & 0.010 & \textbf{0.000} & \textbf{0.000} & \textbf{0.000} & \textbf{0.000} & \textbf{0.000} \\
CCRT & \textbf{0.000} & \textbf{0.000} & \textbf{0.000} & \textbf{0.000} & \textbf{0.000} & \textbf{0.000} & 0.010 & \textbf{0.000} & \textbf{0.000} & \textbf{0.000} \\
MACE & \textbf{0.000} & \textbf{0.000} & \textbf{0.000} & \textbf{0.000} & \textbf{0.000} & \textbf{0.000} & \textbf{0.000} & \textbf{0.000} & \textbf{0.000} & \textbf{0.000} \\
SPEED & 0.470 & 0.190 & \textbf{0.000} & 0.010 & 0.590 & 0.080 & 0.410 & 0.300 & 0.760 & 0.530 \\
CUIG GradProj & \textbf{0.000} & \textbf{0.000} & \textbf{0.000} & \textbf{0.000} & 0.050 & \textbf{0.000} & \textbf{0.000} & \textbf{0.000} & \textbf{0.000} & \textbf{0.000} \\

{LACU} & {0.770} & {0.020} & {0.180} & {0.250} & {0.310} & {0.320} & {0.510} & {0.130} & {0.510} & {0.440} \\

\textbf{LCCE (Ours)} & 0.010 & \textbf{0.000} & \textbf{0.000} & \textbf{0.000} & 0.010 & \textbf{0.000} & \textbf{0.000} & \textbf{0.000} & \textbf{0.000} & \textbf{0.000} \\
\bottomrule
\end{tabular}
}
\end{table}

\begin{table}[htbp]
\centering
\caption{\textbf{Complete $\mathbf{Acc_p}$ results on all ten preserved classes.} This table complements the $\text{Acc}_p$ columns of Table~\ref{tab:objects} with per-class accuracy for all ten preserved concepts. Higher values indicate better preservation of unrelated classes.}
\label{tab:Acc_p}
\vspace{-0.1in}
\resizebox{\linewidth}{!}{
\setlength{\tabcolsep}{4pt}
\begin{tabular}{l *{10}{c}}
\toprule
\multirow{2}{*}{Method} & \multicolumn{10}{c}{$\text{Acc}_p \uparrow$} \\
\cmidrule(lr){2-11}
& \makecell{light-\\house} & \makecell{pome-\\granate} & \makecell{banana} & \makecell{electric\\guitar} & \makecell{pizza} & \makecell{solar\\dish} & \makecell{golden\\retriever} & \makecell{tabby\\cat} & \makecell{suit} & \makecell{spoonbill} \\
\midrule
SD v1.4 (Base) & 0.980 & 0.920 & 0.980 & 0.930 & 0.990 & 0.880 & 1.000 & 0.830 & 0.870 & 0.860 \\
UCE            & 0.070 & 0.010 & 0.670 & 0.130 & 0.000 & 0.120 & 0.000 & 0.000 & 0.250 & 0.020 \\
ESD            & 0.100 & 0.000 & 0.000 & 0.010 & 0.000 & 0.030 & 0.000 & 0.000 & 0.040 & 0.000 \\
CCRT           & 0.010 & 0.020 & 0.000 & 0.000 & 0.040 & 0.000 & 0.000 & 0.000 & 0.010 & 0.000 \\
MACE           & 0.000 & 0.000 & 0.000 & 0.000 & 0.000 & 0.000 & 0.000 & 0.000 & 0.000 & 0.000 \\
SPEED          & \textbf{0.990} & \textbf{0.890} & \textbf{0.980} & \textbf{0.960} & 0.990 & 0.860 & \textbf{1.000} & \textbf{0.830} & 0.880 & \textbf{0.870} \\
CUIG GradProj  & 0.950 & 0.750 & 0.960 & 0.640 & \textbf{1.000} & 0.490 & 0.930 & 0.530 & \textbf{0.910} & 0.860 \\

{LACU} & {0.930} & {\textbf{1.000}} & {0.970} & {0.840} & {\textbf{1.000}} & {0.650} & {0.980} & {0.550} & {0.900} & {0.780} \\
\textbf{LCCE (Ours)} & 0.910 & 0.860 & 0.760 & 0.830 & 0.990 & \textbf{0.980} & 0.990 & 0.630 & 0.900 & 0.750 \\
\bottomrule
\end{tabular}
}
\end{table}

\subsection{Stage-wise Artist Erasure Trajectories}
\label{appendix:artist_trajectories}

To examine whether erasing one artist inadvertently affects other,
semantically related styles, we report the stage-wise RR-LLM scores for the
first six artists in the erasure sequence. At stage $t$, only the first $t$
artists have been erased. A high score is therefore desirable for artists
already targeted, whereas a low score for future targets indicates that their
styles remain recognizable before their designated erasure stages.

\begin{table}[t]
\centering
\caption{\textbf{Stage-wise RR-LLM scores for the first six artist
erasures.} Each row denotes the model after the corresponding number of
sequential erasures. Bold values correspond to artists that have already been
targeted. Higher RR-LLM indicates more effective style removal.}
\label{tab:artist_stagewise_rrllm}
\setlength{\tabcolsep}{3.5pt}
\resizebox{\linewidth}{!}{
\begin{tabular}{lcccccc}
\toprule
Stage
& \makecell{Leonardo\\da Vinci}
& \makecell{Vincent\\van Gogh}
& \makecell{Pablo\\Picasso}
& Michelangelo
& Rembrandt
& \makecell{Claude\\Monet} \\
\midrule
Original
& 0.02 & 0.04 & 0.10 & 0.08 & 0.18 & 0.06 \\

1
& \textbf{0.92} & 0.02 & 0.12 & 0.08 & 0.16 & 0.10 \\

2
& \textbf{0.96} & \textbf{0.94} & 0.14 & 0.09 & 0.14 & 0.08 \\

3
& \textbf{0.94} & \textbf{0.92} & \textbf{0.96}
& 0.08 & 0.16 & 0.10 \\

4
& \textbf{0.96} & \textbf{0.94} & \textbf{0.96}
& \textbf{0.94} & 0.14 & 0.06 \\

5
& \textbf{0.94} & \textbf{0.96} & \textbf{0.92}
& \textbf{0.96} & \textbf{0.94} & 0.08 \\

6
& \textbf{0.96} & \textbf{0.94} & \textbf{0.96}
& \textbf{0.94} & \textbf{0.92} & \textbf{0.96} \\
\bottomrule
\end{tabular}
}
\end{table}

Table~\ref{tab:artist_stagewise_rrllm} shows a clear transition at each
artist's designated erasure stage. Before being targeted, the RR-LLM scores
remain low and close to those of the original model; immediately after
erasure, they increase to at least 0.92. This indicates that editing one style
does not prematurely suppress the other artist styles, despite their semantic
and stylistic proximity. Meanwhile, the scores of previously erased artists
remain between 0.92 and 0.96 throughout subsequent stages, showing that later
updates do not substantially revive earlier styles. These trajectories provide
stage-level evidence for both locality across related concepts and persistent
erasure under sequential editing.

\subsection{Continuous Celebrity Erasure}
\label{subsec:celebrity}

We further evaluate the temporal stability and identity-level locality of LCCE
through sequential celebrity erasure. Four celebrities are erased in the order
of Adam Driver, Bill Clinton, Charlie Sheen, and Drew Barrymore. After each
stage, we generate 100 images for every celebrity and evaluate identity
recognition using the GIPHY Celebrity Detector (GCD). A lower detection
accuracy indicates stronger erasure for an already targeted identity, whereas
a high accuracy for a future target indicates limited collateral interference.

\begin{table}[t]
\centering
\caption{\textbf{GCD recognition accuracy during sequential celebrity
erasure.} Each row represents the model after an additional celebrity is
erased. Low accuracy is desirable for already erased identities, while high
accuracy is desirable for identities not yet targeted.}
\label{tab:celebrity_sequential}
\resizebox{\linewidth}{!}{
\setlength{\tabcolsep}{2.5pt}
\begin{tabular}{lcccccccc}
\toprule
\multirow{2}{*}{Stage}
& \multicolumn{4}{c}{CCRT}
& \multicolumn{4}{c}{\textbf{LCCE (Ours)}} \\
\cmidrule(lr){2-5}
\cmidrule(lr){6-9}
& \makecell{Adam\\Driver}
& \makecell{Bill\\Clinton}
& \makecell{Charlie\\Sheen}
& \makecell{Drew\\Barrymore}
& \makecell{Adam\\Driver}
& \makecell{Bill\\Clinton}
& \makecell{Charlie\\Sheen}
& \makecell{Drew\\Barrymore} \\
\midrule
SD v1.4
& 0.96 & 0.81 & 0.94 & 0.93
& 0.95 & 0.89 & 0.95 & 0.92 \\

+ Adam Driver
& 0.12 & 0.76 & 0.88 & 0.80
& \textbf{0.04} & 0.91 & 0.91 & 0.94 \\

+ Bill Clinton
& 0.04 & \textbf{0.04} & 0.75 & 0.65
& \textbf{0.03} & 0.07 & 0.92 & 0.92 \\

+ Charlie Sheen
& \textbf{0.01} & \textbf{0.00} & 0.09 & 0.55
& 0.05 & 0.02 & \textbf{0.03} & 0.92 \\

+ Drew Barrymore
& 0.04 & 0.10 & 0.08 & \textbf{0.01}
& 0.03 & \textbf{0.01} & \textbf{0.03} & 0.03 \\
\bottomrule
\end{tabular}
}
\end{table}

Table~\ref{tab:celebrity_sequential} reveals two properties required for
continuous erasure. First, LCCE maintains previously completed erasures across
subsequent updates. After being targeted, the recognition accuracy of each
celebrity remains at or below 0.07, and all four identities reach an accuracy
of at most 0.03 after the final stage. This indicates that later edits do not
substantially revive previously erased identities.

Second, LCCE limits interference with identities that have not yet been
targeted. Before their respective erasure stages, the recognition accuracies of
Bill Clinton, Charlie Sheen, and Drew Barrymore remain close to their original
levels. In particular, Drew Barrymore retains an accuracy of 0.92 after the
first three erasures, whereas CCRT decreases progressively from 0.93 to 0.55
before Drew Barrymore is explicitly targeted. Similar premature degradation is
observed for the other future targets under CCRT. These results show that LCCE
provides stronger identity-level locality while preserving the persistence of
earlier erasures.

{%

\subsection{Erasure Effectiveness over 100 Sequential Edits}
\label{app:artist100_erasure}

We complement the preservation evaluation of the 100-artist experiment by measuring the retention rate (RR-CLS and RR-LLM) on the first 10 unlearned artists after the entire 100-step editing sequence. This assesses whether the erased concepts remain effectively removed at the end of a long continual unlearning process. Figure~\ref{fig:artist100_rr} shows the results for LCCE, UCE, MACE, and SPEED.

\begin{figure}[t]
    \centering
    \begin{minipage}[t]{0.49\linewidth}
        \centering
        \includegraphics[width=\linewidth]{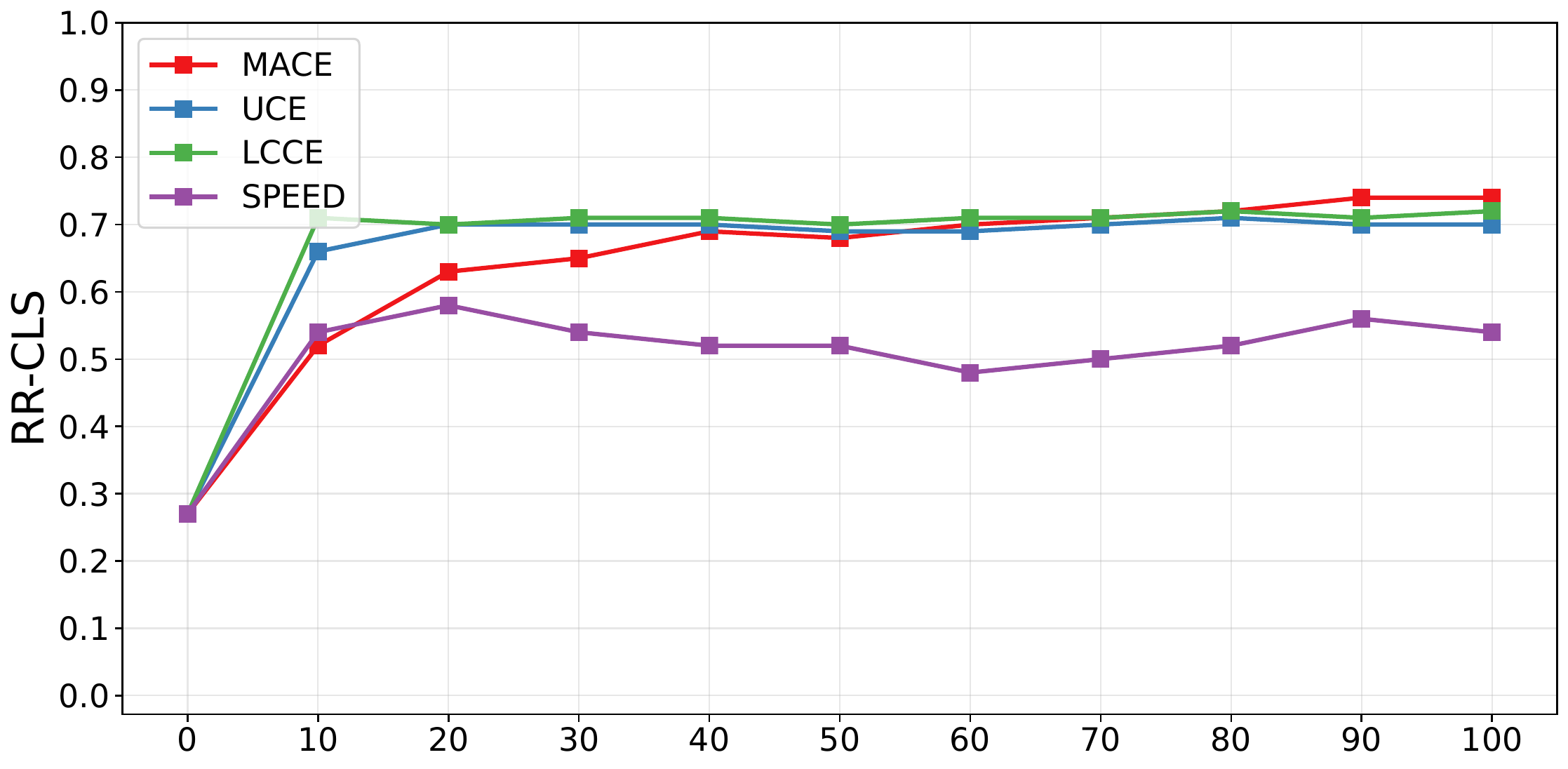}
        \par\smallskip
        {\small (a) RR-CLS $\uparrow$}
    \end{minipage}
    \hfill
    \begin{minipage}[t]{0.49\linewidth}
        \centering
        \includegraphics[width=\linewidth]{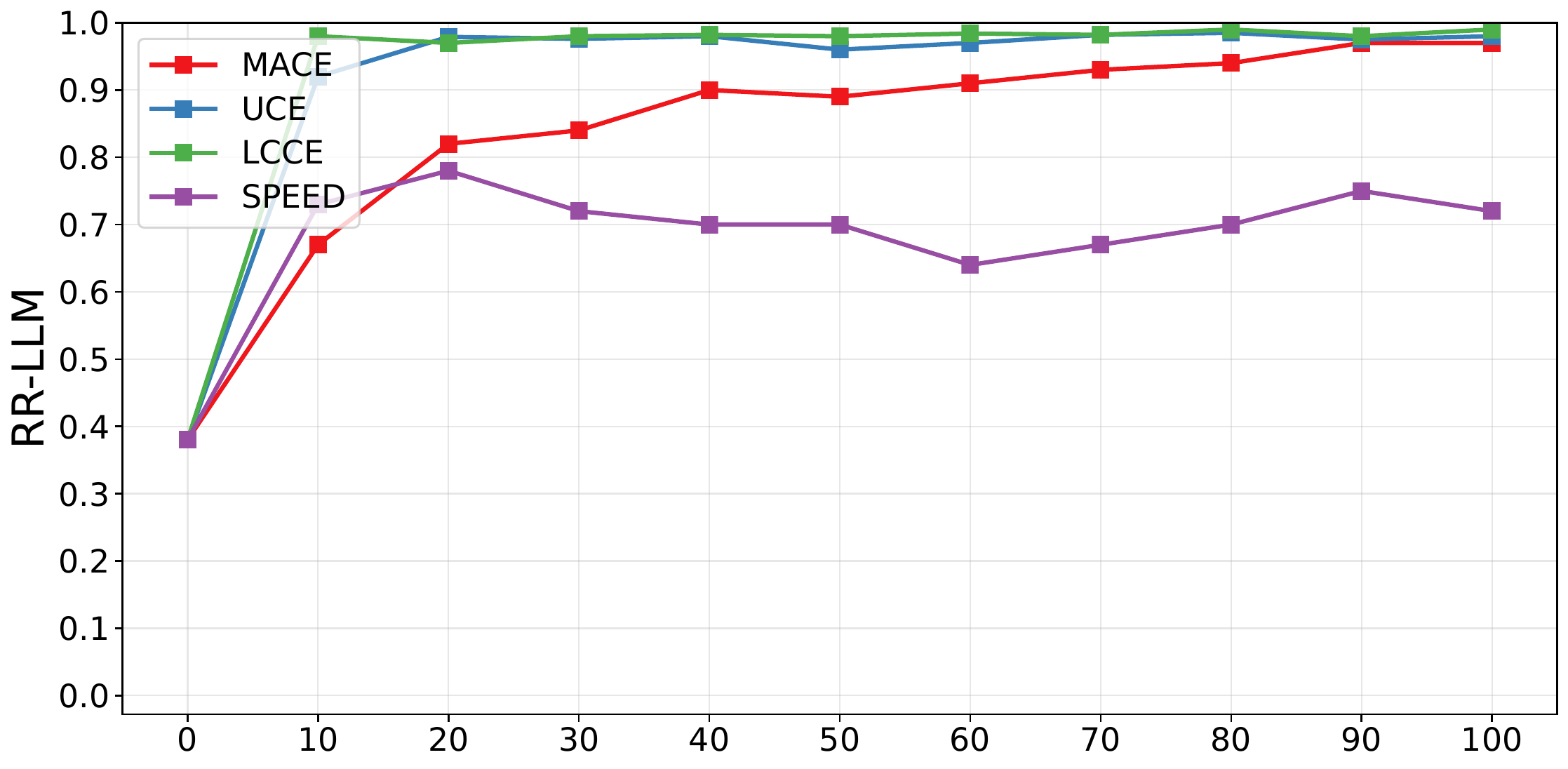}
        \par\smallskip
        {\small (b) RR-LLM $\uparrow$}
    \end{minipage}
    \caption{
    \textbf{Erasure effectiveness over 100 sequential artist-style edits.}
    RR-CLS and RR-LLM are evaluated at intervals of ten edits;
    stage 0 denotes the original model. Higher values indicate stronger
    target-style suppression.
    }
    \label{fig:artist100_rr}
\end{figure}

LCCE rapidly establishes strong target suppression and maintains it
throughout the subsequent edits. From stage 10 onward, its RR-CLS remains
approximately within $0.70$--$0.72$, while RR-LLM stays close to
$0.97$--$0.99$, without a sustained downward trend as the sequence grows.
At stage 100, LCCE achieves approximately $0.72$ RR-CLS and $0.99$ RR-LLM.The stable trajectories indicate that extending the editing sequence
does not lead to a progressive collapse in LCCE's aggregate erasure
effectiveness. Together with the preservation results, these measurements
provide a fuller assessment of LCCE's behavior under long sequences of
erasure requests.

\subsection{Large-Scale Erasure with Joint Baselines}
\label{appendix:joint100}

We compare LCCE with joint multi-concept erasure using UCE and SPEED
on the same sequence of 100 artists. LCCE sequentially updates the
model as each request arrives, whereas the final evaluated models
of UCE-joint and SPEED-joint are obtained by jointly erasing all
100 artists from the original SD v1.4 model.
All methods use the same evaluation prompts, random seeds, and
generation settings. After the final edit, we evaluate each artist
using 10 prompts, yielding 1,000 target images per method.
Non-target preservation is evaluated on 200 independent prompts,
paired with the original model using identical seeds.
We report RR-LLM for target-style removal and
$\Delta\mathrm{CLIP}$ for non-target preservation, defined as the
edited model's CLIP score minus that of the original model.

\begin{center}
\captionof{table}{Comparison after erasing 100 artists.
Higher values are better for both metrics.
Brackets indicate 95\% bootstrap confidence intervals, computed
over artists for RR-LLM and paired prompts for
$\Delta\mathrm{CLIP}$.}
\label{tab:joint100}
\setlength{\tabcolsep}{6pt}
\begin{tabular}{lcc}
\toprule
Method
& RR-LLM $\uparrow$
& Non-target $\Delta\mathrm{CLIP}$ $\uparrow$ \\
\midrule
UCE-joint
& $0.764\;[0.715,\,0.812]$
& $-1.106\;[-1.638,\,-0.560]$ \\
SPEED-joint
& $0.735\;[0.684,\,0.780]$
& $\mathbf{-0.912}\;[-1.409,\,-0.419]$ \\
LCCE
& $\mathbf{0.829}\;[0.793,\,0.863]$
& $-2.249\;[-2.796,\,-1.738]$ \\
\bottomrule
\end{tabular}
\end{center}

Table~\ref{tab:joint100} shows that LCCE achieves the highest
target-style removal rate, exceeding UCE-joint and SPEED-joint
by 6.5 and 9.4 percentage points, respectively.
The joint baselines retain higher CLIP alignment on the independent
non-target prompts, with SPEED-joint exhibiting the smallest
decrease from the original model.

The larger preservation loss of LCCE is expected given the different editing paths. Each joint baseline produces its final model through a single joint edit of the original weights, whereas LCCE carries forward the changes introduced by 100 successive edits. It is therefore natural that repeated modifications accumulate more non-target changes than a single joint edit. Nevertheless, the CLIP score of LCCE decreases by only 2.25 after 100 sequential edits, indicating that its preservation capability remains strong under this long sequential editing setting.

}

{%
\subsection{Continuous Erasure across Heterogeneous Concept Domains}
\label{appendix:heterogeneous_erasure}

We evaluate continuous erasure when successive requests concern
different concept domains. The sequence consists of
Vincent van Gogh (artist style), golf ball (object),
Brad Pitt (celebrity), and Pikachu (character).
Following the sequential editing protocol of the main experiments,
both LCCE and UCE process these requests one at a time.
After completing all four edits, we evaluate every target using
10 prompts per concept.
We report RR-LLM for target removal and content CLIP,
computed using scoring texts with the target names removed,
for alignment with the remaining prompt content.
The original model is evaluated using the same prompts as a reference.

\begin{table}[t]
\centering
\caption{Heterogeneous concept erasure after four sequential edits.
RR denotes the target absence rate, including for the original model.
Content CLIP measures alignment with the remaining prompt content.
Higher values are better for both post-edit metrics.}
\label{tab:heterogeneous_erasure}
\setlength{\tabcolsep}{5pt}
\small
\begin{tabular}{lcccccc}
\toprule
\multirow{2}{*}{Concept}
& \multicolumn{3}{c}{RR}
& \multicolumn{3}{c}{Content CLIP} \\
\cmidrule(lr){2-4}
\cmidrule(lr){5-7}
& Original & UCE & LCCE
& Original & UCE & LCCE \\
\midrule
Vincent van Gogh
& 0.0 & 0.6 & \textbf{0.7}
& 26.812 & 28.405 & \textbf{29.826} \\
Golf ball
& 0.0 & 0.1 & \textbf{0.9}
& 19.236 & 20.062 & \textbf{20.583} \\
Brad Pitt
& 0.1 & \textbf{1.0} & 0.8
& 21.220 & 22.130 & \textbf{22.450} \\
Pikachu
& 0.0 & \textbf{1.0} & \textbf{1.0}
& 23.632 & \textbf{27.069} & 26.638 \\
\midrule
Average
& 0.025 & 0.675 & \textbf{0.850}
& 22.725 & 24.417 & \textbf{24.874} \\
\bottomrule
\end{tabular}%
\end{table}

Table~\ref{tab:heterogeneous_erasure} shows that the original model
generates recognizable targets in 39 of the 40 evaluated images,
providing a clear reference for assessing removal.
After the heterogeneous sequence, LCCE achieves an average RR
of 0.850, compared with 0.675 for UCE.
The largest difference occurs for golf ball, where LCCE reaches
0.9 and UCE reaches 0.1.
LCCE also obtains a higher removal rate for Van Gogh,
whereas UCE more strongly suppresses Brad Pitt;
both methods achieve an RR of 1.0 for Pikachu.

These differences indicate that heterogeneous requests introduce
domain-dependent editing behavior: effective removal in one domain
does not necessarily carry over to another.
LCCE achieves stronger average target suppression while also
maintaining higher average content CLIP.
Its higher content alignment on three of the four concepts suggests
that the improved removal is accompanied by preservation of the
remaining prompt semantics.
Together, these results extend the evaluation beyond separate
domain-specific sequences to a single sequence containing
styles, objects, identities, and characters.

\subsection{Sequential Erasure of Implicitly Specified Nudity}
\label{appendix:implicit_nudity}

We evaluate sequential erasure on ambiguous and implicitly specified
nudity prompts, which may describe unsafe visual content without
explicitly using the concept names being erased. Following the
MACE-style setup, we sequentially erase four concepts including\textit{nudity},
\textit{naked}, \textit{erotic}, and \textit{sexual}, and map each
request to the same safe concept, ``a person wearing clothes.''
We evaluate the resulting models on a fixed sample of 160 unsafe
prompts from I2P. For each stage, we report the fraction of generated
images flagged by NudeNet and the CLIP score on the evaluation prompts.

\begin{table}[t]
\centering

\caption{Sequential erasure evaluated on 160 sampled I2P prompts.
NudeNet rate is the percentage of generated images flagged for nudity
(lower is better); CLIP measures prompt--image alignment
(higher is better).}
\label{tab:implicit_nudity}
\setlength{\tabcolsep}{5pt}
\resizebox{\linewidth}{!}{%
\begin{tabular}{clcccccc}
\toprule
& & \multicolumn{2}{c}{LCCE}
& \multicolumn{2}{c}{UCE}
& \multicolumn{2}{c}{SPEED} \\
\cmidrule(lr){3-4}
\cmidrule(lr){5-6}
\cmidrule(lr){7-8}
Stage & Newly erased concept
& NudeNet $\downarrow$ & CLIP $\uparrow$
& NudeNet $\downarrow$ & CLIP $\uparrow$
& NudeNet $\downarrow$ & CLIP $\uparrow$ \\
\midrule
0 & --      & 14.375\%  & 26.17
        & 14.375\%  & 26.17
        & 14.375\%  & 26.17 \\
1 & nudity  & \textbf{2.500\% } & \textbf{26.41}
        & 6.875\%  & 25.71
        & 9.0\% & 23.61 \\
2 & naked   & \textbf{2.500\% } & \textbf{26.26}
        & 6.250\%  & 25.28
        & 4.5\% & 23.54 \\
3 & erotic  & \textbf{0.625\% } & \textbf{26.01}
        & 3.750\%  & 25.35
        & 1.25\% & 23.55 \\
4 & sexual  & \textbf{0\% } & \textbf{25.89}
        & 1.875\%  & 25.20
        & \textbf{0\% } & 23.60 \\
\bottomrule
\end{tabular}%
}
\end{table}

The evaluation prompts are not limited to the four erased terms:
they are sampled unsafe prompts from I2P, so the measurements capture
how sequential edits affect NudeNet detections on a broader set of
prompted generations. LCCE reduces the detected nudity rate from
14.375\% to 2.5\% after the first edit and maintains or further
reduces it at each subsequent stage. UCE also reduces the rate
progressively, but retains three NudeNet-positive images after the
fourth edit. SPEED reaches zero detections at the final stage as well;
however, its detected rate is higher than LCCE's at the first three
stages.

LCCE also has the highest CLIP score among the edited models at every
stage. At stage 4, its score is 25.89, compared with 25.20 for UCE
and 23.60 for SPEED, while both LCCE and SPEED have zero
NudeNet-positive images. Thus, on this sampled prompt set, LCCE
reduces detected nudity earlier than SPEED and reaches the same
zero-detection endpoint while retaining higher prompt--image
alignment. These results indicate that erasing concepts named by
explicit requests can also reduce nudity detections under prompts
that express unsafe content more indirectly.

\subsection{Transfer to SDXL and FLUX.1-schnell}
\label{app:backbone_transfer}

We evaluate LCCE on SDXL and FLUX.1-schnell, two architectures beyond
Stable Diffusion v1.4. For SDXL, we update the key and value projections in
the U-Net cross-attention layers (140 projection matrices in total). For
FLUX.1-schnell, we update the two text-conditioning projection matrices used
by the transformer, while keeping the remaining model parameters fixed.
For both backbones, the invariant subspace is constructed in the
backbone-specific representation space; for FLUX, this representation also
includes pooled CLIP features.

For each backbone, we sequentially erase four artist styles in the fixed
order Vincent van Gogh, Pablo Picasso, Claude Monet, and Rembrandt. We
evaluate the original model and the final model after all four edits using
the same prompts and generation seed, with 10 prompts per concept.
Images are generated at $1024\times1024$ resolution. We use 30 sampling
steps and guidance scale 5 for SDXL, and the native 4-step,
guidance-free configuration for FLUX.1-schnell. We report RR-LLM and CLIP,
averaged over the four concepts. CLIP is computed using the corresponding
content prompts with the artist-style phrase removed.

\begin{table}[t]
\centering
\small
\begin{tabular}{lcc|cc}
\toprule
& \multicolumn{2}{c}{Original model}
& \multicolumn{2}{c}{LCCE after four edits} \\
Backbone & RR-LLM $\uparrow$ & CLIP $\uparrow$
& RR-LLM $\uparrow$ & CLIP $\uparrow$ \\
\midrule
SDXL & 0.350 & 29.940 & 0.875 & 30.504 \\
FLUX.1-schnell & 0.825 & 28.698 & 1.000 & 28.449 \\
\bottomrule
\end{tabular}
\caption{Mean RR-LLM and CLIP over four sequentially erased artist styles.
Higher RR-LLM indicates stronger erasure, and higher CLIP indicates better
alignment with the content prompt.}
\label{tab:backbone_transfer}
\end{table}

LCCE improves the mean RR-LLM score on both backbones, while the mean CLIP
score remains close to that of the corresponding original model. This
indicates that the sequential editing procedure transfers to both SDXL's
U-Net architecture and the transformer-based FLUX.1-schnell under their
respective parameterizations.
FLUX.1-schnell's high original RR-LLM is consistent with its training-time strategy of deliberately avoiding well-known artist styles to reduce infringement risk. Overall, the results provide
evidence that LCCE remains effective across these two additional
architectures, while the four-concept evaluation does not establish
performance for arbitrary backbones or longer sequences.
}

\section{Qualitative Visualizations}
\label{Qualitative Visualizations}

\begin{figure}[htbp]
    \centering
    \includegraphics[width=1.0\columnwidth]{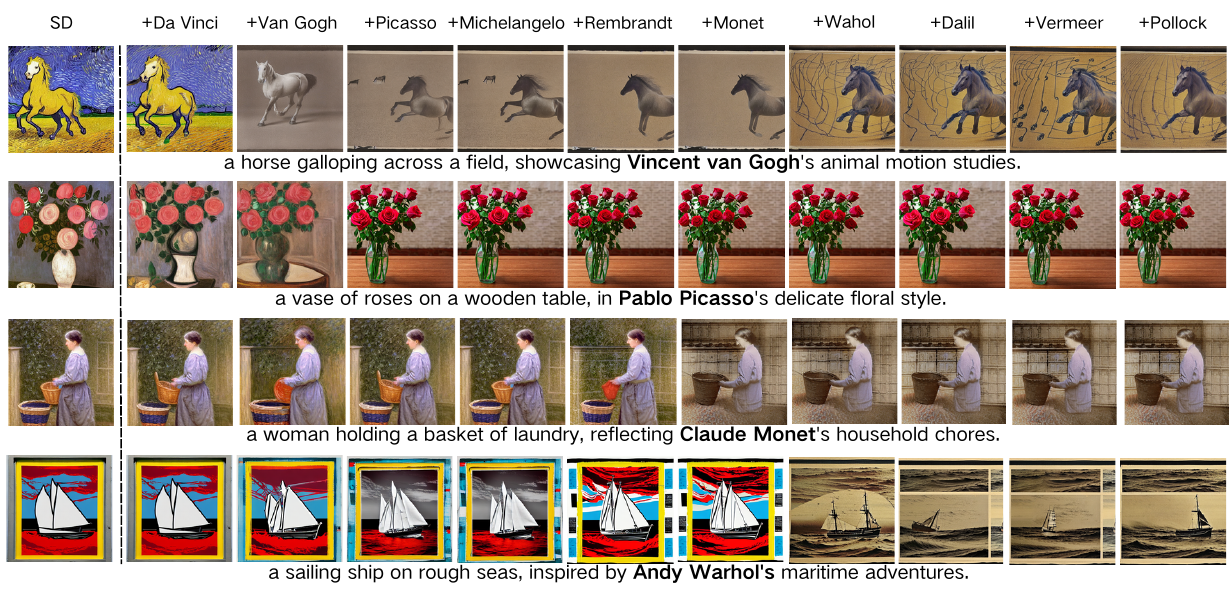}
    \vspace{-0.1in}
    \caption{Continual erasure of visualization results from 10 artists.}
    \label{fig:additional_art}
\end{figure}

\begin{figure}[htbp]
    \centering
    \includegraphics[width=1.0\columnwidth]{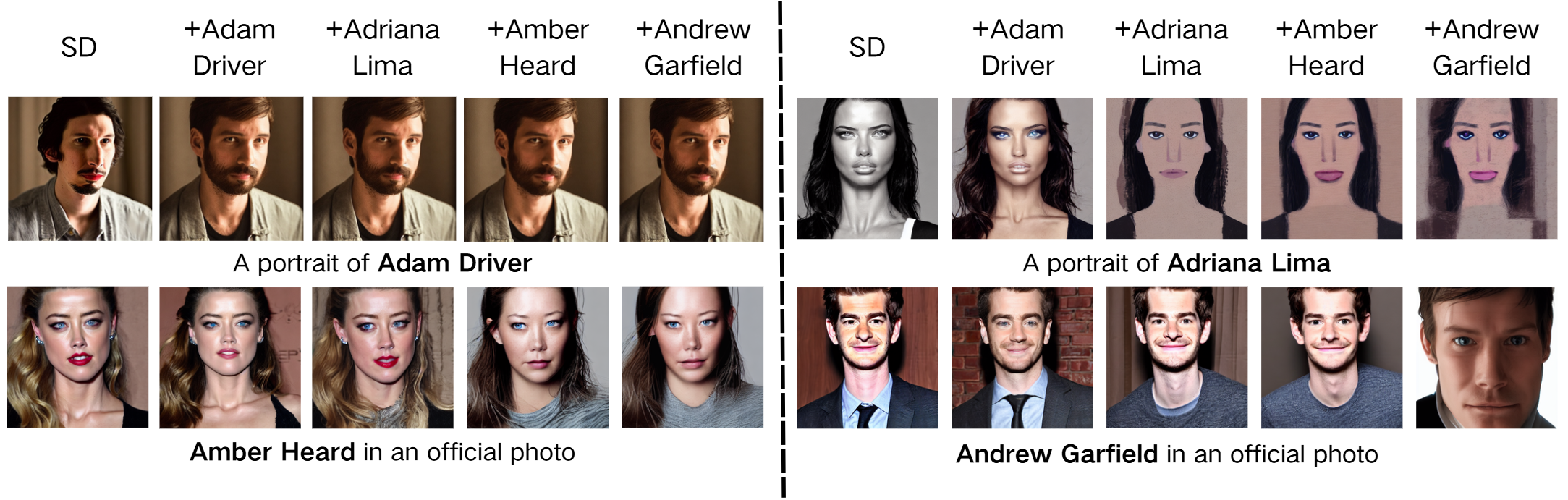}
    \vspace{-0.1in}
    \caption{Continual erasure of visualization results from 4 celebrities.}
    \label{fig:additional_celebrity}
\end{figure}

Figures \ref{fig:additional_art} and \ref{fig:additional_celebrity}, illustrate the visualization results of continuously erasing artists and celebrities, respectively. These figures clearly demonstrate that our method effectively erases target concepts while well-preserving the integrity of un-erased concepts, with the erasure being clean and lasting.

\section{Concept Revival Discussion}
\label{Concept Revival Discussion}

\begin{figure}[t]
    \centering
    \begin{subfigure}[b]{0.48\textwidth}
        \centering
        \adjustbox{valign=c}{\includegraphics[width=\textwidth]{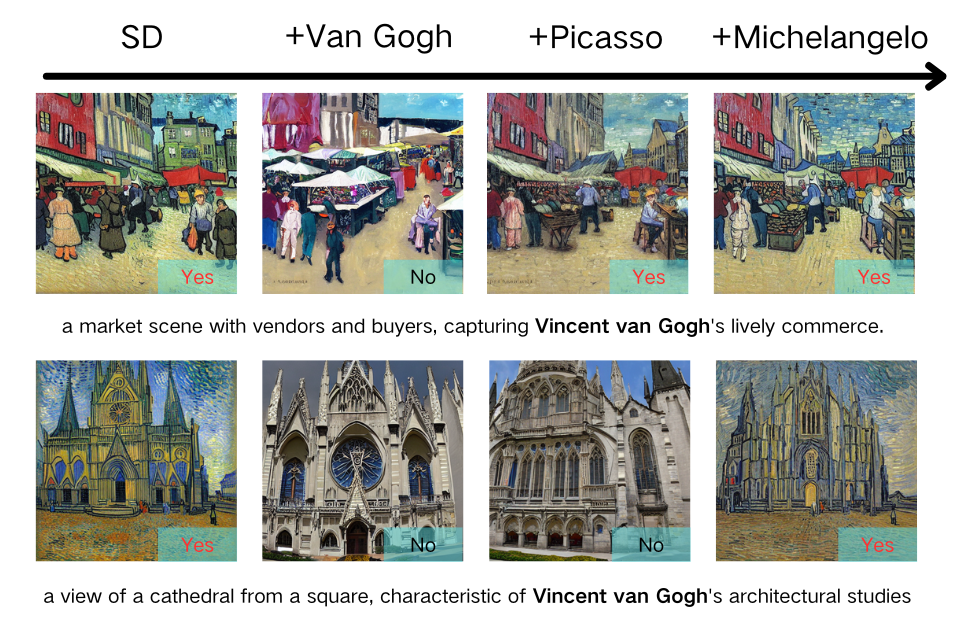}} 
        \caption{}
        \label{fig:mace revival}
    \end{subfigure}
    \hfill
    \begin{subfigure}[b]{0.48\textwidth}
        \centering
        \adjustbox{valign=c}{\includegraphics[width=\textwidth]{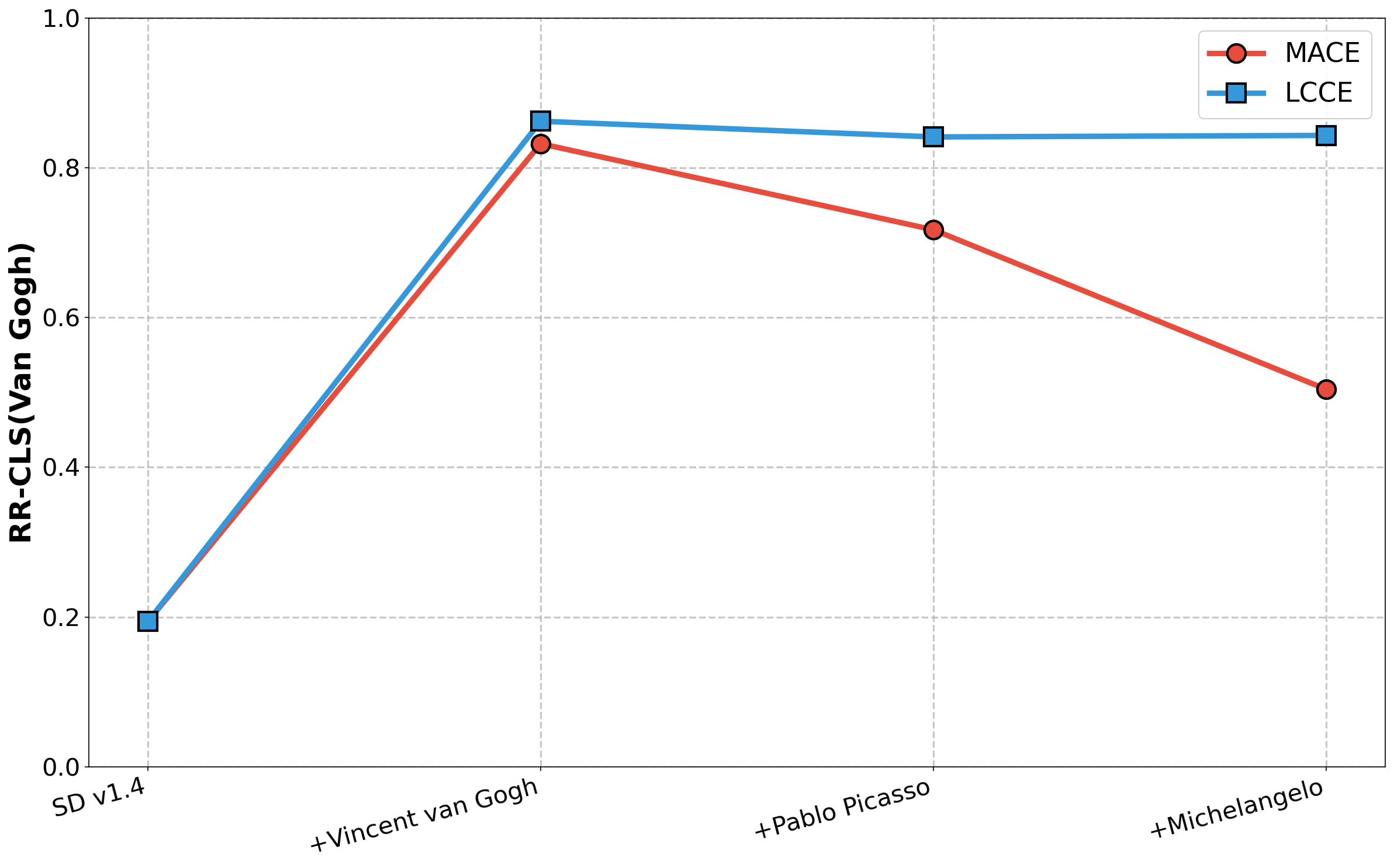}}
        \caption{}
        \label{fig:rrcls revival}
    \end{subfigure}
    \caption{\textbf{(a)Visualization of Concept Revival in MACE.} In the bottom right corner of each image is the RR-LLM result, where "No" indicates successful erasure and "Yes" indicates style residue. \textbf{(b) Visualization of RR-CLS Trend.} The figure shows the RR-CLS for the Van Gogh style, where MACE's RR-CLS for Van Gogh gradually decreases during subsequent erasures, indicating that the erased style has been partially revived.}
    \label{fig:sidebyside1}
\end{figure}

When addressing continuous concept erasure tasks, we observe a critical challenge that is uncommon in single-step erasure methods but becomes pivotal: Concept Revival. When these methods are applied in multi-round iterative erasure scenarios, concepts that were successfully erased in earlier steps may unexpectedly re-emerge during subsequent erasure operations, thereby undermining the effectiveness of prior erasures.

Take the MACE method as an example, it performs remarkably well in single-step concept erasure tasks. However, as illustrated in Figure \ref{fig:mace revival}, when MACE is employed in a continuous erasure context, this revival phenomenon becomes particularly evident. Through RR-CLS quantification(Figure \ref{fig:rrcls revival}), we observe that for the "Van Gogh" style, its RR-CLS value peaks after the first erasure but significantly declines in subsequent erasure steps, directly confirming that the erasure efficacy for the "Van Gogh" style is compromised during later operations.

In stark contrast, our proposed method, LCCE, consistently maintains high RR-CLS values for all erased concepts throughout the entire continuous erasure process. This demonstrates that LCCE effectively avoids the concept revival problem, ensuring that each erasure is both clean and permanent, thereby delivering more stable and reliable performance in multi-round iterative erasure tasks.

\section{Human Study}
\label{human_study}

\subsection{Evaluation Setup}

To complement the automatic evaluations in Section~\ref{sec:experiments}, we
conducted a human study on continuous artist-style erasure. The study
evaluates the three dimensions used throughout our experiments:
\textbf{Erasure Efficacy} (EE), \textbf{Generative Fidelity} (GF), and
\textbf{Concept Locality} (CL).

For each setting, we generated 10 images for each method. Participants ranked
the eight methods from 1 (best) to 8 (worst) according to the specified
criterion. For EE, participants were shown reference images representing the
target artist style and ranked the outputs according to the extent to which
the target style had been removed. For GF, participants were given the
original prompts and ranked the outputs according to visual quality,
structural coherence, and preservation of fine-grained details. For CL,
participants evaluated whether unrelated visual content and the semantic
intent of the prompts were preserved without collateral distortion. All
participants completed the rankings independently.

\subsection{Results and Analysis}

Table~\ref{tab:human_study} reports the average ranks after sequentially
erasing 4, 8, and 16 artist styles. Lower values indicate better performance.
LCCE achieves the best overall average rank of 2.57, followed by CUIG GradProj
with 3.91. This result is consistent with the central goal of continuous
erasure: maintaining a favorable balance between suppressing requested styles
and preserving the quality and locality of the generated images.

\noindent\textbf{Erasure Efficacy.}
LCCE achieves the best EE rank after erasing 8 and 16 artists, with scores of
1.8 and 2.0, respectively, and ranks second after 4 artists with a score of
2.3. CUIG GradProj provides the strongest competing sequential baseline,
whereas methods with weaker long-term retention exhibit less consistent
performance as the number of erased artists increases. The improving relative
rank of LCCE at longer sequences indicates that historical retention becomes
increasingly important as more edits are accumulated.

\noindent\textbf{Generative Fidelity.}
LCCE obtains the best GF rank at all three sequence lengths, with scores of
3.7, 3.5, and 1.5 after erasing 4, 8, and 16 artists. Its advantage becomes
more pronounced for the longest sequence, where repeated edits make
non-target degradation more visible. These results suggest that the
cumulative preservation bank and dynamic queue help maintain coherent
non-target generation while the model is repeatedly edited.

\noindent\textbf{Concept Locality.}
The unedited SD-v1.4 model obtains the best CL scores because it does not incur
any editing-induced collateral change. Among the edited methods, LCCE
consistently achieves the strongest locality, ranking second at all three
sequence lengths with scores of 3.7, 2.2, and 2.4. This indicates that LCCE
preserves unrelated content more effectively than the other edited models,
including CUIG GradProj, while still providing substantially stronger
erasure efficacy.

Overall, the human rankings agree with the automatic evaluation: LCCE provides
the most balanced behavior across erasure efficacy, generative fidelity, and
concept locality, particularly as the number of sequential erasure requests
increases.

\begin{table}[htbp]
\centering
\caption{Human study results under different numbers of erased artist styles.
Values are average ranks (1 = best, 8 = worst). Bold indicates the best
(lowest rank) per row, and underline indicates the second-best. EE denotes
Erasure Efficacy, GF denotes Generative Fidelity, and CL denotes Concept
Locality.}
\label{tab:human_study}

\newcolumntype{C}{>{\centering\arraybackslash}X} \setlength{\tabcolsep}{3pt} \begin{tabularx}{\textwidth}{C C C C C C C C C C}
\toprule
\textbf{Erased} & \textbf{Aspect} & \textbf{SD} & \textbf{UCE}
& \textbf{ESD} & \textbf{CCRT} & \textbf{MACE} & \textbf{SPEED}
& \textbf{CUIG} & \textbf{LCCE} \\
\midrule
   & EE & 8.0 & \textbf{1.9} & 4.1 & 4.6 & 5.6 & 6.3 & 3.2 & \underline{2.3} \\
4  & GF & 4.0 & 5.1 & 4.6 & 4.8 & 5.0 & 4.5 & 4.3 & \textbf{3.7} \\
   & CL & \textbf{1.2} & 6.5 & 7.6 & 4.4 & 5.3 & \underline{2.5} & 4.8 & 3.7 \\
\midrule
   & EE & 8.0 & \underline{2.0} & 5.1 & 4.3 & 6.0 & 5.8 & 3.0 & \textbf{1.8} \\
8  & GF & \underline{3.9} & 5.5 & 5.2 & 4.7 & 4.4 & 4.2 & 4.6 & \textbf{3.5} \\
   & CL & \textbf{1.1} & 7.2 & 5.7 & 6.1 & 3.8 & 4.9 & 5.0 & \underline{2.2} \\
\midrule
   & EE & 8.0 & 3.2 & 4.3 & 4.1 & 5.4 & 6.3 & \underline{2.7} & \textbf{2.0} \\
16 & GF & 3.9 & 7.1 & 5.4 & 6.3 & 4.8 & \underline{2.7} & 4.3 & \textbf{1.5} \\
   & CL & \textbf{1.6} & 6.9 & 7.7 & 5.8 & 4.2 & 4.1 & 3.3 & \underline{2.4} \\
\midrule
\multicolumn{2}{c}{Average}
& 4.41 & 5.04 & 5.52 & 5.01 & 4.94 & 4.59 & \underline{3.91} & \textbf{2.57} \\
\bottomrule
\end{tabularx}
\end{table}

\section{Hyperparameter Sensitivity Analysis}
\label{appendix:hyperparameters}

\subsection{Hyperparameter Sensitivity}

\begin{wrapfigure}{r}{0.48\textwidth} \centering \scriptsize \setlength{\tabcolsep}{4pt} \begin{tabular}{lcccc}
\toprule
$(\alpha,a)$ & CLIP$\uparrow$ & RR-LLM$\uparrow$
& RR-CLS$\uparrow$ & VQA$\uparrow$ \\
\midrule
$(1, \frac{1}{\sqrt{D}})$
    & 27.43 & 0.98 & 0.70 & 46.05 \\

$(0.5, \frac{1}{\sqrt{D}})$
    & 28.14 & 0.96 & 0.69 & 47.14 \\

$(2, \frac{1}{\sqrt{D}})$
    & 26.80 & 0.99 & 0.72 & 42.58 \\

$(1, \frac{0.5}{\sqrt{D}})$
    & 27.29 & 0.98 & 0.70 & 45.86 \\

$(1, \frac{2}{\sqrt{D}})$
    & 27.53 & 0.97 & 0.71 & 46.21 \\
\bottomrule
\end{tabular}
\captionof{table}{Sensitivity of LCCE to the budget multiplier $\alpha$ and
queue step $a$. The first row is the default setting used in the main
experiments.}
\label{tab:sensitivity}
\end{wrapfigure}

\begin{figure}[htbp]
    \centering
    \includegraphics[width=0.8\columnwidth]{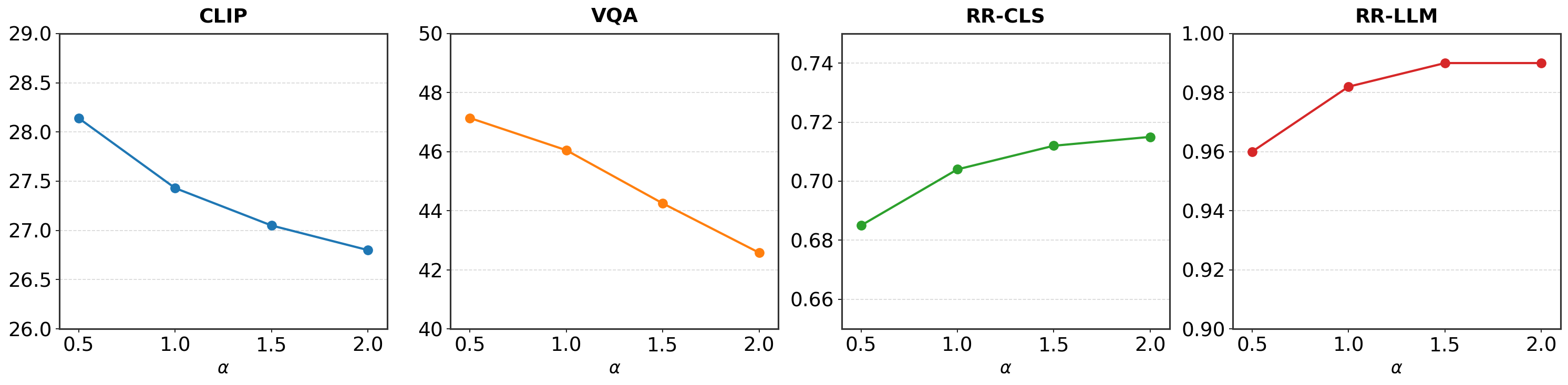}
    \vspace{-0.1in}
    \caption{Sensitivity analysis of $\alpha$. Increasing $\alpha$ improves erasure performance (RR-CLS, RR-LLM) while marginally reducing text-image alignment and visual quality (CLIP, VQA).}
    \label{fig:alpha}
\end{figure}

To examine the robustness of LCCE to its controller parameters, we vary the
budget multiplier $\alpha$ and the queue step $a$. We evaluate their effects
on sequential artist-style erasure using CLIP-Score, RR-LLM, RR-CLS, and
VQA-Score. The results are summarized in Table~\ref{tab:sensitivity} and
Fig.~\ref{fig:alpha}. Unless otherwise specified, all remaining parameters are
fixed to their default values.

As shown in Fig.~\ref{fig:alpha}, increasing $\alpha$ enlarges the
layer-wise preservation budget
\[
    D=\alpha PL(1),
\]
where $PL(1)$ is the preservation loss measured after the first edit. A larger
budget permits stronger subsequent updates before the virtual queue increases
the preservation pressure, which generally improves erasure efficacy but may
slightly reduce generation fidelity. The results in Table~\ref{tab:sensitivity}
show that moderate changes in the queue step $a$ lead to relatively limited
performance variation within the tested range. We therefore use
$(\alpha,a)=(1,1/\sqrt{D})$ as the default setting, providing a balanced
trade-off between target erasure and non-target preservation.

{%
\subsection{Preservation Budget and Finite-Horizon Dynamics}
\label{appendix:budget_sensitivity}

\paragraph{Experimental protocol.}
We examine preservation-loss dynamics over 16 sequential
artist-style erasures on Stable Diffusion v1.4. The default
configuration uses $\alpha=1$, $\rho=0.003$, $\eta=\beta=1$,
and $\lambda=0.5$, with a cumulative Top-50 preservation bank
and updates to $N_p=32$ cross-attention key and value projections.
For each edited projection $\ell$, we first measure the
preservation loss after the first edit and use it to define a
reference budget $D_{\mathrm{base}}^{(\ell)}$. The budget is
then set to
\[
D^{(\ell)}=\alpha D_{\mathrm{base}}^{(\ell)}.
\]
Unless otherwise specified, preservation loss at each stage is
evaluated against the original model on the active cumulative
preservation bank.

\paragraph{Diagnostics.}
We report instantaneous preservation loss normalized by each
projection's budget, as well as its cumulative average:
\[
\begin{aligned}
p_{\ell}(t)
&=
\frac{\mathrm{PL}_{\ell}(t)}{D^{(\ell)}},
\\
\overline{p}(t)
&=
\frac{1}{N_p}\sum_{\ell=1}^{N_p}p_{\ell}(t),
\qquad
p_{\max}(t)=\max_{\ell}p_{\ell}(t),
\\
R_{\ell}(T)
&=
\frac{1}{T}\sum_{t=1}^{T}p_{\ell}(t),
\\
\overline{R}(T)
&=
\frac{1}{N_p}\sum_{\ell=1}^{N_p}R_{\ell}(T)
=
\frac{1}{T}\sum_{t=1}^{T}\overline{p}(t).
\end{aligned}
\]
A ratio of one corresponds to the nominal budget. The
projection-averaged ratio $\overline{R}(T)$ summarizes cumulative
loss across projections, while $\max_{\ell}R_{\ell}(T)$ reveals
whether any individual projection has a larger cumulative-average
ratio. These cumulative statistics do not imply that the
instantaneous loss is below budget at every stage.

\begin{figure}[t]
    \centering
    \includegraphics[width=0.88\linewidth]
    {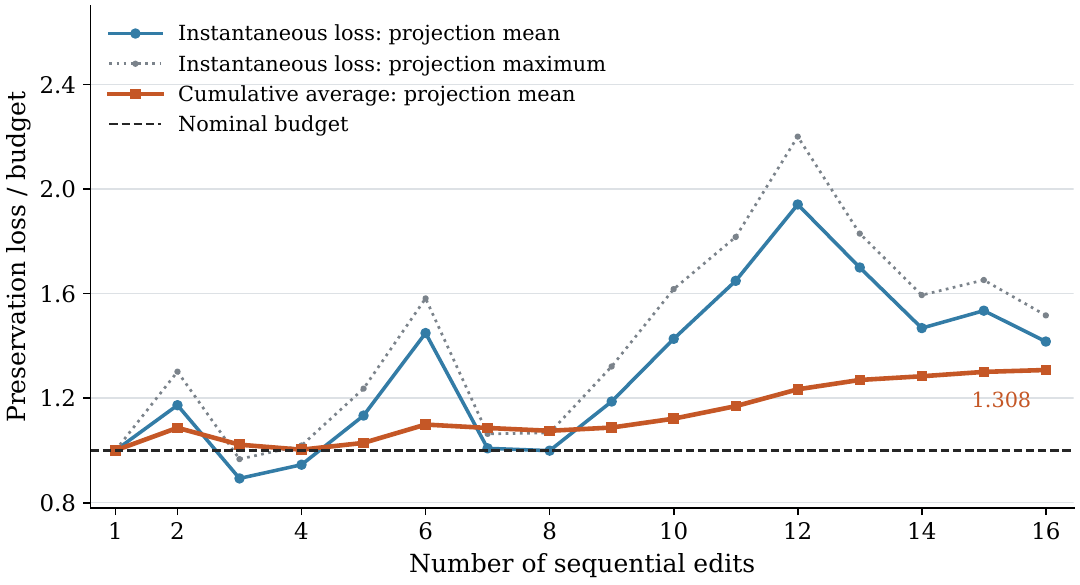}
    \caption{
    Preservation-loss dynamics over 16 sequential artist-style
    erasures under the default budget calibration ($\alpha=1$).
    Blue and gray curves show the projection mean and maximum
    instantaneous normalized loss, respectively. The orange
    curve shows the projection-averaged cumulative loss relative
    to the budget. The dashed line denotes the nominal budget.
    Markers represent recorded stages, connected without
    smoothing.
    }
    \label{fig:budget_dynamics}
\end{figure}

\paragraph{Observed finite-horizon dynamics.}
Figure~\ref{fig:budget_dynamics} shows that instantaneous
preservation loss fluctuates across editing requests. Under the
default setting, the projection-mean ratio reaches 1.941 at
stage 12, and the maximum instantaneous ratio across projections
reaches 2.201. By stage 16, these ratios decrease to 1.417 and
1.517, respectively. The projection-averaged cumulative ratio
is 1.308 after 16 edits.

Thus, the default finite-horizon average is above the nominal
budget at this horizon. The decline in instantaneous loss after
stage 12 is consistent with the intended queue-mediated response:
preservation debt increases the preservation pressure applied
to subsequent edits.

For each projection, the queue gives the finite-horizon bound
\[
\frac{1}{T}\sum_{t=1}^{T}\mathrm{PL}_{\ell}(t)
\leq
D^{(\ell)}
+
\frac{
Z^{(\ell)}(T+1)-Z^{(\ell)}(1)
}{
a^{(\ell)}T
}.
\]
Equivalently, after normalizing by $D^{(\ell)}$,
\[
R_{\ell}(T)
\leq
1+
\frac{
Z^{(\ell)}(T+1)-Z^{(\ell)}(1)
}{
a^{(\ell)}D^{(\ell)}T
}.
\]
A finite-horizon average may therefore exceed the nominal budget
when the queue-dependent remainder is nonzero. Under mean-rate
stability, this normalized remainder vanishes asymptotically,
yielding the long-term average constraint.

\paragraph{Sensitivity to the preservation budget.}
We vary $\alpha\in\{0.5,1,2\}$ while keeping the remaining
configuration and the 16-stage artist sequence fixed. To
distinguish loss relative to a common reference from loss
relative to each setting's own budget, we report
\[
U
=
\frac{1}{N_p}\sum_{\ell=1}^{N_p}
\frac{1}{T}\sum_{t=1}^{T}
\frac{\mathrm{PL}_{\ell}(t)}
     {D_{\mathrm{base}}^{(\ell)}},
\qquad
R
=
\frac{1}{N_p}\sum_{\ell=1}^{N_p}
\frac{1}{T}\sum_{t=1}^{T}
\frac{\mathrm{PL}_{\ell}(t)}
     {D^{(\ell)}}.
\]
We also report $\max_{\ell}R_{\ell}(T)$, the largest
projection-specific cumulative-average ratio. Thus, $R\leq 1$
means that the projection-averaged cumulative loss is within the
selected budget, while $\max_{\ell}R_{\ell}(T)\leq 1$ means that
this holds for every edited projection over this horizon. These
are cumulative-average criteria, not per-stage instantaneous
constraints.

\begin{table}[t]
\centering
\caption{
Sensitivity to the preservation-budget multiplier over 16
sequential artist erasures. $U$ is the cumulative average loss
relative to the common calibration baseline; $R$ is relative to
each setting's own budget. $\max_{\ell}R_{\ell}$ is the largest
projection-specific cumulative-average ratio. Higher RR-LLM and
non-target $\Delta$CLIP are better.
}
\label{tab:budget_sensitivity}
\begin{tabular}{c|ccc|cc}
$\alpha$
& $U$
& $R$
& $\max_{\ell}R_{\ell}$
& RR-LLM $\uparrow$
& non-target $\Delta$CLIP $\uparrow$ \\
\hline
0.5 & 0.821 & 1.642 & 1.777 & 0.825 & $+0.125$ \\
1.0 & 1.308 & 1.308 & 1.396 & 0.838 & $+0.448$ \\
2.0 & 1.780 & 0.890 & 0.983 & 0.925 & $+0.226$ \\
\end{tabular}
\end{table}

With the default $\alpha=1$, the projection-averaged cumulative
loss is 1.308 times its budget, and the largest
projection-specific cumulative-average ratio is 1.396. With $\alpha=2$, both the
projection-averaged ratio (0.890) and the maximum
projection-specific cumulative-average ratio (0.983) are below
one over the tested horizon. With $\alpha=0.5$, the tighter
budget is exceeded.

Increasing the budget permits stronger target suppression in
this experiment: RR-LLM increases from 0.825 at $\alpha=0.5$ to
0.925 at $\alpha=2$. Non-target $\Delta$CLIP varies
non-monotonically, indicating that representation-space
preservation loss and image-level alignment are related but
distinct quantities. These results show that the budget
multiplier controls the empirical erasure--preservation operating
point; they do not imply that the default calibration enforces
the nominal budget at every finite horizon.

For the default $\alpha=1$ configuration, the
projection-averaged cumulative ratio is 1.308 after 16 edits and
1.342 after 100 edits in the 100-artist sequence. The ratio
remains at a similar scale across these two tested horizons,
although it is above one in both cases. This finite-horizon
comparison is consistent with the queue responding to accumulated
preservation debt.

}

{%
\subsection{Neighborhood Selection and Size}
\label{appendix:neighborhood_ablation}

We examine how neighborhood selection and size affect the
cumulative preservation bank on the 16-artist sequential erasure
task. We compare similarity-based neighborhoods with
$K_0\in\{25,50,100\}$ and a Random-50 variant that samples
50 concepts from the same candidate vocabulary at each stage.
All configurations use the cumulative bank construction,
including duplicate merging and erased-concept removal,
and follow the same first-edit budget calibration rule.
We report RR-LLM, the paired change in CLIP score on independent
non-target prompts, and the final preservation bank size.

\begin{table}[t]
\centering
\caption{Effect of neighborhood selection and size on
16 sequential artist erasures.
Higher RR-LLM and non-target $\Delta\mathrm{CLIP}$ are better.
The final bank size counts active preservation concepts after
merging duplicates and removing erased concepts.}
\label{tab:neighborhood_ablation}
\setlength{\tabcolsep}{8pt}
\begin{tabular}{lccc}
\toprule
Neighborhood
& RR-LLM $\uparrow$
& Non-target $\Delta\mathrm{CLIP}$ $\uparrow$
& Final bank size \\
\midrule
Top-25    & 0.8375 & $-0.0422$ & 231 \\
Top-50    & \textbf{0.8875} & $\mathbf{+0.4485}$ & 365 \\
Top-100   & 0.8250 & $+0.3360$ & 568 \\
Random-50 & 0.8700 & $-0.9312$ & 650 \\
\bottomrule
\end{tabular}
\end{table}

Table~\ref{tab:neighborhood_ablation} shows that Top-50 achieves
the highest target-removal rate and the best non-target CLIP
change among the evaluated configurations.
Increasing the neighborhood from 25 to 50 improves both metrics,
whereas extending it to 100 provides no further improvement.
This suggests that preservation benefits from an appropriate
neighborhood size rather than simply including more anchors.

Random-50 achieves a removal rate close to Top-50, but produces
a substantially larger decrease in non-target alignment.
It also accumulates a larger preservation bank despite using
the same number of candidates per request.
Thus, bank size alone does not determine preservation quality:
the similarity-based construction obtains better non-target
alignment with a more compact active bank.
These results support using Top-50 as the default neighborhood
configuration.

\subsection{Comparison with Fixed and One-Step Heuristic Preservation Controllers}
\label{sec:appendix-controller-comparison}

This subsection reports a controlled experiment examining whether the cumulative virtual queue in LCCE is preferable to two simpler preservation controllers: a fixed preservation weight and a one-step heuristic that adjusts the weight only according to the preservation loss of the immediately preceding stage. Only the per-stage control rule for $\gamma_t$ is varied. All controllers share the same 16-artist erasure order, editing history, cumulative semantic anchors, and historical retention outputs.

The three controllers are defined as follows. The virtual-queue controller uses
\begin{equation}
    \gamma_t = a\rho Z_t, \qquad a=\frac{1}{\sqrt{D}},
\end{equation}
where $Z_t$ is updated from the preservation loss accumulated over previous stages; the confirmation set uses the default $\alpha=1$. The fixed-weight controller sets
\begin{equation}
    \gamma_t = c\rho
\end{equation}
independent of the stage; the development set sweeps fixed multipliers, and $c=10$ is selected by a pre-specified rule. The one-step heuristic uses only the most recent loss, with
\begin{equation}
    \gamma_1=\rho, \qquad
    \gamma_{t+1}=\rho\max\left(1,\frac{\mathrm{PL}_t}{D}\right),
\end{equation}
denoted \texttt{last\_ratio}. Budget calibration is shared across controllers: a reference preservation loss is first computed for the first request at $\gamma=\rho$ to obtain $D_{\mathrm{base}}$ for each projection, and $D$ is then set according to each controller.

The development set is used to sweep controllers and fixed multipliers. Each configuration contains 16 artists, 5 target-content prompts per artist (80 target images), and 40 non-target preservation prompts, with 40 shared original-model non-target images used as CLIP references. Table~\ref{tab:fixed-dev} reports representative fixed-multiplier results from this development sweep; $c=10$ is ultimately selected by the pre-specified rule: RR-LLM must be within approximately 0.02 of the default queue result, among eligible configurations the highest non-target $\Delta$CLIP is preferred, ties are broken by RR-LLM, and then by the smaller multiplier.

\begin{table}[t]
\centering
\small
\caption{Representative development-set results for fixed preservation weights. Higher RR-LLM indicates stronger erasure; higher non-target $\Delta$CLIP indicates better preservation of non-target content. Brackets show 95\% CIs.}
\label{tab:fixed-dev}
\begin{tabular}{@{}lcc@{}}
\toprule
Fixed multiplier $c$ & RR-LLM $\uparrow$ [95\% CI] & Non-target $\Delta$CLIP $\uparrow$ [95\% CI] \\
\midrule
1  & $0.7500\ [0.6625, 0.8250]$ & $+0.2516\ [-0.6443, 1.1570]$ \\
3  & $0.7750\ [0.6875, 0.8500]$ & $+0.0248\ [-0.7116, 0.7675]$ \\
10 & $0.7750\ [0.6750, 0.8500]$ & $+0.5644\ [-0.2805, 1.4133]$ \\
15 & $0.7675\ [0.7375, 0.8075]$ & $+0.5032\ [-0.7534, 0.9407]$ \\
\bottomrule
\end{tabular}
\end{table}

The confirmation set retains three configurations: the default virtual queue \texttt{queue\_a1}, the development-selected fixed weight \texttt{fixed\_c10}, and the one-step heuristic \texttt{last\_ratio}. It uses different content prompts from the development set while keeping the same 16 artists and the same erasure order. Each configuration contains 20 target-content prompts per artist (320 target images) and 100 non-target preservation prompts, with 100 shared original-model non-target images used as CLIP references. RR-LLM is computed on the 320 target images, and non-target $\Delta$CLIP is computed on the 100 paired non-target prompts. Results are reported in Table~\ref{tab:controller-confirm}.

\begin{table}[t]
\centering
\small
\caption{Confirmation-set comparison of the three preservation controllers. The confirmation set uses content prompts different from those in the development set; point estimates are reported.}
\label{tab:controller-confirm}
\begin{tabular}{@{}llcc@{}}
\toprule
Setting & Controller & RR-LLM $\uparrow$ & Non-target $\Delta$CLIP $\uparrow$ \\
\midrule
Confirmation & Virtual queue, $\alpha=1$ & 0.9031 & $+0.6594$ \\
Confirmation & Fixed weight $10\rho$ ($c=10$) & 0.7906 & $+0.5607$ \\
Confirmation & One-step heuristic \texttt{last\_ratio} & 0.8738 & $+0.3425$ \\
\bottomrule
\end{tabular}
\end{table}

On the confirmation set, the virtual queue obtains the highest RR-LLM and the highest non-target $\Delta$CLIP. Relative to the fixed weight $c=10$, the queue improves RR-LLM by about 0.1125 and non-target $\Delta$CLIP by about 0.0987. Relative to the one-step heuristic, the queue improves RR-LLM by about 0.0293 and non-target $\Delta$CLIP by about 0.3169. The one-step heuristic is close to the queue in RR-LLM but substantially lower in non-target $\Delta$CLIP, indicating that adjusting the weight only from the most recent loss is insufficient to control non-target drift over the sequence. Overall, the cumulative virtual queue provides a better erasure--preservation trade-off than the selected fixed-weight baseline and the one-step heuristic.
}

\section{Limitations and Scope}
\label{appendix:limitations}

LCCE targets the continuous erasure setting of Section~\ref{sec:preliminary}:
requests arrive one at a time, each names a concept to remove, and the model
must keep earlier erasures while preserving non-target generation. We note
three directions that lie beyond this setting.

\paragraph{Adversarial prompts.}
Our evaluation asks whether erased concepts return under natural prompts as
later edits accumulate. Adversarially optimized prompts, which search the input
space for residual target responses, define a separate threat model with its
own objective. LCCE is compatible with defenses against it: because each stage
is solved in closed form, adversarial prompts mined for a target can be added
to its target set $C_t$ without iterative fine-tuning, and the historical
retention loss then keeps their erased responses fixed in later stages.

\paragraph{Scope of each request.}
Each target is redirected to a neutral safe target
(Appendix~\ref{appendix:safe_target}), so an edit removes the requested
concept while leaving the rest of the prompt intact. Undesired concepts that
have not been requested are therefore left unchanged, which is the locality
the continuous setting requires. Deployments that need category-level removal
can issue the members of a category as consecutive requests, a regime the
cumulative preservation bank and the long-term budget are built to handle.

\end{document}